\documentclass[sigconf]{acmart}
\AtBeginDocument{%
  }

\usepackage{algorithm}
\usepackage{algorithmic}
\usepackage{graphicx}
\usepackage{subcaption}
\usepackage{enumitem}
\setlist[itemize]{nosep}
\usepackage{tabularx}
\newcolumntype{Y}[1]{>{\raggedright\arraybackslash\hsize=#1\hsize}X}
\usepackage{xspace}
\newcommand{\alg}{\text{ScaleGNN-PE}\xspace}

\copyrightyear{2027}
\acmYear{2027}
\setcopyright{cc}
\setcctype{by}
\acmConference[KDD '27]{Proceedings of the 33rd ACM SIGKDD Conference on Knowledge Discovery and Data Mining V.1}{August 01--05, 2027}{San Jose, CA, USA}
\acmBooktitle{Proceedings of the 33rd ACM SIGKDD Conference on Knowledge Discovery and Data Mining V.1 (KDD '27), August 01--05, 2027, San Jose, CA, USA}
\acmDOI{10.1145/3862868.3871681}
\acmISBN{979-8-4007-3134-1/2027/08}
\begin{document}

\title{Scaling Graph Neural Bandits to Million-Molecule Virtual Screening}

\author{Zakaria Shams Siam}
\orcid{0000-0002-7502-2285}
\authornote{These authors contributed equally to this work.}
\affiliation{%
  \institution{University at Albany}
  \city{Albany}
  \state{NY}
  \country{United States}
}
\email{zsiam@albany.edu}

\author{Yongchan Hong}
\orcid{0009-0009-8866-1690}
\authornotemark[2]
\affiliation{%
  \institution{University of Southern California}
  \city{Los Angeles}
  \state{CA}
  \country{United States}
}
\email{hongyong@usc.edu}

\author{Vsevolod Katritch}
\orcid{0000-0003-3883-4505}
\affiliation{%
  \institution{University of Southern California}
  \city{Los Angeles}
  \state{CA}
  \country{United States}
}
\email{katritch@usc.edu}

\author{Yan Liu}
\orcid{0000-0002-7055-9518}
\affiliation{%
  \institution{University of Southern California}
  \city{Los Angeles}
  \state{CA}
  \country{United States}
}
\email{yanliu.cs@usc.edu}

\author{Jian Kang}
\orcid{0000-0003-3902-7131}
\affiliation{%
  \institution{Mohamed bin Zayed University of Artificial Intelligence}
  \city{Abu Dhabi}
  \country{United Arab Emirates}
}
\email{jian.kang@mbzuai.ac.ae}

\author{Chong Liu}
\orcid{0000-0002-7028-7508}
\affiliation{%
  \institution{University at Albany}
  \city{Albany}
  \state{NY}
  \country{United States}
}
\email{cliu24@albany.edu}

\renewcommand{\shortauthors}{Zakaria Shams Siam et al.}

\begin{abstract} 
Molecules are naturally represented as graphs, making graph neural networks well suited for virtual screening. However, scaling graph-bandit methods to millions of molecules remains computationally challenging. Graph neural network phased elimination (GNN-PE) is theoretically grounded but repeatedly retrains its model and rescans the entire candidate pool for uncertainty-based exploration and confidence-based elimination. We introduce ScaleGNN-PE, which makes phased-elimination graph bandits practical at scale through two complementary compressions. Parameter-space compression reuses model parameters across episodes through warm-start fine-tuning, with optional parameter-efficient adaptation to reduce uncertainty-feature storage. Graph-domain compression replaces exhaustive pool scans with representatives selected via matrix-free pivoted Cholesky factorization. Together, they preserve GNN-PE's phased exploration--elimination structure while reducing redundant computation. We evaluate ScaleGNN-PE on QM9, ZINC, and million-scale screening tasks for a SARS-CoV-2 target (3CLPro) and two cancer targets (RTCB and 6T2W). On million-molecule libraries, ScaleGNN-PE reduces peak screening GPU memory by approximately $2\times$ with full fine-tuning and $330\times$ with last-layer tuning relative to Gaussian process (GP) baselines. Including preprocessing, 300 screening rounds take 6.9--9.2\,min, achieving $1.4$--$1.8\times$ speedups over GNN-SS and $2.6$--$3.5\times$ over GP baselines. Within 300\,s of screening on 3CLPro, full fine-tuning recovers 72.1 distinct top-5\% molecules on average, compared with 48.9 for GNN-SS and 4.5 for the best GP baseline using frozen GNN embeddings. ScaleGNN-PE remains feasible at scales where GNN-PE and GNN-UCB exhaust GPU memory, enabling phased-elimination graph bandits for million-molecule virtual screening.
\end{abstract}

\ccsdesc[500]{Computing methodologies~Online learning settings}
\ccsdesc[500]{Computing methodologies~Neural networks}
\ccsdesc[300]{Applied computing~Computational biology}

\keywords{Bandit Optimization, Virtual Screening, Drug Discovery, Graph Neural Network, Large-scale Screening}

\maketitle

\section{Introduction}
Molecules are naturally represented as graphs, with atoms as nodes and
chemical bonds as edges. This correspondence makes graph neural networks
(GNNs) a natural and widely used choice for learning molecular
representations by aggregating information across local chemical
environments
\citep{duvenaud2015convolutional,gilmer2017neural,yang2019analyzing}.
In drug screening, these representations support the prediction of
molecular properties and target-specific scores, allowing promising
compounds to be prioritized for further evaluation.

However, drug screening faces a widening gap between searchable chemical space and evaluation capacity. Modern make-on-demand libraries contain hundreds of millions to billions of candidate molecules \citep{lyu2019ultralarge,gorgulla2020opensource}. Evaluating every candidate through high-fidelity simulation or laboratory assays is prohibitively expensive. This has motivated learning-guided screening methods that evaluate only a carefully selected fraction of the library and use the observed outcomes to prioritize the remaining candidates \citep{gentile2022deepdocking,graff2021molpal}. At million-molecule scale, however, oracle efficiency alone does not guarantee computational scalability: a sequential method that repeatedly retrains its surrogate or scores the complete library can remain prohibitively slow even when it evaluates only a small fraction of the molecules. The internal candidate-selection machinery must therefore scale with the library itself.

Bandit optimization provides a principled framework for this sequential
screening problem. At each round, the learner selects a candidate, observes
its outcome, and uses the accumulated observations to balance exploration
of uncertain candidates against exploitation of candidates predicted to be
promising \citep{srinivas2010gaussian,zhou2020neuralucb}. For
graph-structured candidate spaces, GNN-PE combines a GNN reward estimator
with uncertainty estimates derived from the graph neural tangent kernel
(GNTK) \citep{kassraie2022graph}. It organizes screening into episodes of
uncertainty-driven exploration followed by confidence-based elimination,
and provides a sublinear regret guarantee whose leading rate does not
depend on the number of nodes in each graph. This statistical scalability
with respect to graph size makes GNN-PE an appealing foundation 
for sequential drug screening.

However, statistical scalability with graph size is at the cost of computational scalability with the number of candidate graphs.
The original
GNN-PE procedure repeatedly performs three operations that become costly for
large molecular libraries. First, after each episode,
it retrains the parameters of the reward model from scratch without reusing the previous episode's optimization progress.
Second, uncertainty-driven exploration repeatedly
scores every active candidate to identify a maximum-uncertainty query.
Third, confidence-based elimination again evaluates predictions and
uncertainties across the active pool to determine which candidates remain.
These operations are manageable on moderate-sized graph domains but become
a major bottleneck when the library contains one million molecules. In this
regime, repeated retraining and exhaustive pool evaluation can dominate the
learning loop before the next scientific evaluation is selected
\citep{kassraie2022graph}.

We introduce \alg, a scalable practical realization of GNN-PE for million-molecule drug screening. \alg addresses parameter-space and
candidate-pool bottlenecks through two complementary mechanisms. In parameter space, episode $e$ is initialized from the parameters learned in episode
$e-1$, allowing the reward model to reuse representations and optimization
progress across the screening process. The framework supports both
full-model warm-start fine-tuning and parameter-efficient adaptation
\citep{hu2022lora}. In the candidate pool, \alg avoids exhaustive
active-pool scoring both when selecting exploration queries and when
determining which candidates survive confidence-based elimination. It uses
a Weisfeiler--Lehman graph kernel \citep{shervashidze2011weisfeiler} to construct compact representative sets
through pivoted
Cholesky factorization. When approximation is enabled, predictions and
uncertainties computed for the representatives are propagated to the
remaining pool through nearest-representative assignment. Parameter reuse
and representative-based pool evaluation form two modular acceleration axes
that can be studied independently or combined. \alg retains the phased
exploration--elimination structure of GNN-PE while targeting practical
computational scalability rather than extending its original confidence or
regret guarantees.

We evaluate sequential graph-bandit screening on three libraries of one million molecules each. GNN-PE and GNN-UCB exhaust the available GPU memory, while \alg completes 300 evaluations. We compare hit discovery against GNN-SS~\citep{wanghenderson2023gnnss}, GP acquisition rules and uniform sampling. Batch screening systems such as MolPAL~\citep{graff2021molpal} and Deep Docking~\citep{gentile2022deepdocking} address a related setting and are outside this empirical comparison.

\noindent\textbf{Contributions.}
Our main contributions are as follows:
\begin{itemize}[leftmargin=*]
   \item We identify and characterize the gap between the statistical
scalability of graph neural bandits with respect to individual graph size
and their computational scalability with respect to the number of candidate
graphs. We isolate episode-wise retraining, exhaustive uncertainty scoring
during exploration, and exhaustive confidence-bound evaluation during
elimination as the primary obstacles to applying GNN-PE to
million-molecule screening.

    \item We combine warm-start adaptation with a matrix-free Weisfeiler--Lehman index for molecular graphs. Exploration and elimination can use representatives independently. For low-rank adaptation we initialize both adapter factors with small nonzero entries so that setting one factor to zero does not suppress the other factor's initialization gradients.

    \item We separate the costs of the two compressions and measure the screening-quality trade-off. At one million molecules, last-layer tuning alone takes 1,237\,s per round on 3CLPro. Scoring 1,000 representatives reduces this to 0.83\,s per round. Across three targets, the alignment between representatives and their cluster members helps explain where this approximation recovers high-scoring molecules.
\end{itemize}

\section{Related Work}

\noindent\textbf{Graph learning for molecular property prediction.} 
Early graph convolutional models learned differentiable molecular fingerprints directly from molecular graphs \citep{duvenaud2015convolutional}, while message-passing neural networks established a general framework for molecular property prediction \citep{gilmer2017neural}. Subsequent work has demonstrated that graph-based representations can provide strong task-specific predictors across a range of molecular benchmarks \citep{yang2019analyzing}. \alg builds on this representational advantage, but considers a different learning setting: rather than fitting a predictor on a fixed labeled dataset, the GNN is repeatedly updated within a sequential decision process that must select which molecules to evaluate next.

\noindent\textbf{Learning-guided virtual screening.}
These methods train surrogate models on a small set of evaluated molecules and use their predictions to prioritize the remaining candidates. Representative systems include Deep Docking \citep{gentile2022deepdocking}, MolPAL \citep{graff2021molpal}, OpenVS \citep{zhou2024openvs}, and recent large-scale ML-guided docking pipelines \citep{luttens2025rapid}. These studies show that learned surrogates can greatly reduce the number of docking evaluations needed to find high-scoring molecules.

MolPAL is particularly relevant to our work because it frames screening as pool-based active learning and supports uncertainty-aware acquisition rules. To select each new batch, it still applies the model and acquisition function across the molecular pool. Even with fewer oracle calls, the cost of scoring a large library at each step can remain high. \alg addresses this bottleneck by accelerating both model adaptation and graph search in a confidence-based sequential screening algorithm.

\noindent\textbf{Bayesian optimization and graph neural bandits.}
Bayesian optimization for molecular discovery has used continuous latent representations \citep{gomezbombarelli2018automatic}, graph-generative models \citep{jin2018junction}, and structured search spaces that favor molecules amenable to synthesis \citep{korovina2020chembo}. These approaches commonly aim to generate or optimize new molecules. Our goal is to find high-value candidates in a fixed molecular library with a limited number of evaluations.

Our work is more directly connected to kernel and neural bandit methods. GP-UCB provides a principled mechanism for confidence-based exploration \citep{srinivas2010gaussian}, while neural UCB methods replace fixed kernels with representations learned by neural networks \citep{zhou2020neuralucb,kassraie2022neural}. GNN-PE specializes this idea to graph-structured actions and combines GNN-based confidence estimation with phased elimination \citep{kassraie2022graph}. Its analysis provides regret guarantees that depend on the complexity of the individual graphs rather than only on the number of candidate graphs. Computationally, however, the original implementation retrains its GNN within each episode and repeatedly scans the active graph set during both acquisition and elimination.

GNN-SS is the closest existing scalable graph-neural Bayesian optimization method \citep{wanghenderson2023gnnss}. It reduces acquisition cost by evaluating randomly sampled candidate subsets and uses feature projections to make uncertainty estimation more efficient. \alg takes a complementary, phased-elimination perspective. Instead of treating candidate subsampling as a single acquisition approximation, we expose training, uncertainty-driven exploration, and confidence-based elimination as three distinct computational components and allow each to be accelerated separately. This distinction is important because exploration seeks a single high-uncertainty query, whereas elimination must decide which candidates to keep across the active pool. The two operations may thus favor different approximation strategies.

\noindent\textbf{Scalable inference and efficient adaptation.}
A broad literature improves the computational scalability of Gaussian-process (GP) and kernel-based sequential learning through adaptive sketches \citep{calandriello2019adaptive}, finite-dimensional feature approximations \citep{mutny2018quadrature}, and low-rank matrix factorizations such as pivoted Cholesky decomposition \citep{harbrecht2012pivoted}. These techniques can reduce the cost of posterior updates and uncertainty computation, but they do not necessarily remove the linear dependence on the number of actions incurred by explicit acquisition maximization or elimination over a finite candidate set.

\alg also speeds up learning in parameter space. It warm-starts the GNN in episode $e$ from the parameters learned in episode $e-1$ instead of training from scratch. We further consider parameter-efficient updates via low-rank adaptation \citep{hu2022lora} and last-layer tuning, which is related to neural-linear bandit models \citep{nabati2021neurallinear}. Because warm-starting can change both optimization behavior and generalization \citep{ash2020warmstarting}, we evaluate these choices empirically and do not assume that the original theoretical guarantees carry over.

\noindent\textbf{Positioning of \alg.}
Our goal is to scale phased elimination for graph neural bandits to fixed libraries of millions of molecules. We retain the original GNN architecture and make no new regret claims. We identify how training and graph search limit GNN-PE at this scale, show how to accelerate both, and measure the trade-offs between runtime, memory use, and screening quality.

\section{Preliminaries}\label{sec:pre}

\subsection{Problem Setup}
\label{sec:setup}
Sequential molecular screening is naturally a bandit problem: at each round we perform an expensive oracle evaluation on one candidate and then must balance exploring uncertain molecules against exploiting promising ones. The traditional approach is applying Bayesian optimization to a fixed vector embedding of each molecule, e.g., a Gaussian process over Morgan fingerprints or a pretrained encoder's latent code. This separates representation from acquisition: the embedding is frozen, but the GP posterior updates with each observation, and a $d'$-dimensional concatenated-feature kernel makes the statistical complexity grow with the graph size. Graph bandits instead learn the reward model on the graph itself. The original GNN-PE analysis exploits permutation invariance to obtain a regret bound whose leading rate is independent of the number of nodes per graph~\citep{kassraie2022graph}. We therefore adopt the graph-bandit formulation.

\noindent\textbf{Graph bandit optimization.}
Let $\mathcal{G}$ be a finite pool of $n=|\mathcal{G}|$ molecular graphs, each with $N$ nodes and $d$-dimensional node features. Each node is an atom and each edge is a chemical bond. So, $N$ is the atom count and the node features encode atom type and local chemical environment. The graph thus captures the molecular structure that governs binding and physicochemical behavior. A candidate's reward is obtained from an expensive oracle which could be a physics-based docking simulation or a wet-lab assay. So only a small fraction of the library can ever be evaluated. The unknown reward $f^{*}:\mathcal{G}\rightarrow\mathbb{R}$ (a molecular property, e.g., docking score) lies in $\mathcal{H}_{k_{\mathrm{GNN}}}$, the reproducing kernel Hilbert space (RKHS) of the GNTK, with $\|f^{*}\|_{k_{\mathrm{GNN}}}\le B$, i.e., $f^{*}$ is assumed smooth with respect to the GNTK. At each round $t$ the learner selects $G_{t}\in\mathcal{G}$ and observes $y_{t}=f^{*}(G_{t})+\varepsilon_{t}$, where $\varepsilon_{t}$ is zero-mean $\sigma$-sub-Gaussian noise. The goal is to discover as many high-scoring molecules as possible under a strict screening budget, i.e., to reach $$G^{*}=\arg\max_{G\in\mathcal{G}}f^{*}(G),$$
and its near-optima quickly. Because real screening is time-constrained and model updates as well as candidate selection compete with the docking oracle for compute, our primary metric is time-based hit discovery. Let $\mathcal{A}(\tau)=\{G_{t}:\tau_{t}\le\tau\}$ be the molecules evaluated by wall-clock time $\tau$ and $\mathcal{T}_{\kappa}$ the true top-$\kappa\%$ of the library by reward. We report Hits@$\kappa\%$$(\tau)=|\mathcal{A}(\tau)\cap\mathcal{T}_{\kappa}|$, the number of distinct top-$\kappa\%$ molecules found within budget $\tau$, for $\kappa\in\{1,5\}$ and $\tau\le300$\,s. As a secondary, sanity-check metric on the small controlled pools ($|\mathcal{G}|{=}1{,}000$), we use cumulative regret $
R_{T}=\sum_{t=1}^{T}\bigl(f^{*}(G^{*})-f^{*}(G_{t})\bigr)$,
which measures statistical decision quality. We additionally report end-to-end runtime (with and without one-time cache construction) and peak allocated CUDA memory as computational-efficiency metrics.
In virtual screening each evaluation is an expensive oracle call (e.g.\ docking), so $T\ll n$, with $n$ ranging from thousands to millions of candidates.

\subsection{The GNN-PE algorithm}

\noindent\textbf{Reward model and confidence sets.}
Following \citet{kassraie2022graph}, $f^{*}$ is estimated by an $L$-layer GNN $f_{\mathrm{GNN}}(G;\boldsymbol{\theta})$ of width $m$ acting on aggregated node features $\bar{h}_{G,j}$ and mean-pooling over nodes, with parameters $\boldsymbol{\theta}\in\mathbb{R}^{p}$ ($p$ is the total number of network parameters), initialized in the lazy neural tangent kernel (NTK) regime.
Let
\begin{equation*}
\mathbf{g}(G):=\nabla_{\boldsymbol{\theta}}
f_{\mathrm{GNN}}(G;\boldsymbol{\theta}_{0})\in\mathbb{R}^{p}
\end{equation*}
denote the network gradient at initialization, which induces the GNTK $k_{\mathrm{GNN}}(G,G')=\mathbf{g}(G)^{\!\top}\mathbf{g}(G')/m$. The posterior mean and variance that define the confidence set
$\mathcal{C}_{t}(G)=[\hat{\mu}_{t}(G)\pm\beta\hat{\sigma}_{t}(G)]$, where $\beta>0$ is the exploration coefficient, are
\begin{align}
\hat{\mu}_{t}(G)&=f_{\mathrm{GNN}}(G;\boldsymbol{\theta}^{(J)}_{t}),
\label{eq:mu}\\
\hat{\sigma}^{2}_{t}(G)&=\frac{\mathbf{g}(G)^{\!\top}}{\sqrt{m}}
\Bigl(\lambda\mathbf{I}+\tfrac{1}{m}\textstyle\sum_{i\le t}
\mathbf{g}(G_{i})\mathbf{g}(G_{i})^{\!\top}\Bigr)^{\!-1}
\frac{\mathbf{g}(G)}{\sqrt{m}} .
\label{eq:sigma}
\end{align}
The inverted matrix in eq.~\eqref{eq:sigma}, $\mathbf{V}_{t}=\lambda\mathbf{I}+\tfrac{1}{m}\sum_{i\le t}\mathbf{g}(G_{i})\mathbf{g}(G_{i})^{\!\top}$ with regularizer $\lambda>0$, is the (regularized) precision of the GNTK posterior. As is standard in neural-bandit practice, we keep only its diagonal, the precision vector $\mathbf{u}_{t}\in\mathbb{R}^{p}$, with $[\mathbf{u}_{0}]_{j}=\lambda$ and $\mathbf{u}_{t}=\mathbf{u}_{t-1}+\mathbf{g}(G_{t})\odot\mathbf{g}(G_{t})/m$, giving
\begin{equation}
\hat{\sigma}^{2}_{t}(G)=\frac{1}{m}\sum_{j=1}^{p}
\frac{[\mathbf{g}(G)]_{j}^{2}}{[\mathbf{u}_{t}]_{j}} .
\label{eq:sigmadiag}
\end{equation}
Eq.~\eqref{eq:sigma}--\eqref{eq:sigmadiag} follow \citep{kassraie2022graph} with the empirical GNTK covariance accumulated as a running sum instead of the running average. This is the standard denormalized precision of neural-bandit implementations~\citep{zhou2020neuralucb}. $\lambda$ and $\beta$ are considered as tunable hyperparameters accordingly.

\noindent\textbf{GNN-PE and its two bottlenecks.}
GNN-PE proceeds in episodes over a shrinking set $\mathcal{G}_{e}$ of plausible maximizers. Within episode $e$ it performs pure exploration
\begin{equation}
G_{t}=\arg\max_{G\in\mathcal{G}_{e}}\hat{\sigma}_{t-1}(G),
\label{eq:explore}
\end{equation}
and at the end of the episode eliminates provably sub-optimal graphs with slack $\epsilon\ge 0$,
\begin{equation}
\mathcal{G}_{e+1}\!\leftarrow\!\Bigl\{G\in\mathcal{G}_{e}:
\hat{\mu}_{e}(G)+\beta\hat{\sigma}_{e}(G)+2\epsilon\ \ge
\max_{G'\in\mathcal{G}_{e}}\bigl[\hat{\mu}_{e}(G')-\beta\hat{\sigma}_{e}(G')\bigr]\Bigr\}.
\label{eq:eliminate}
\end{equation}
This is benign for the small synthetic domains on which GNN-PE was originally evaluated but structure-based virtual screening works on a different scale. For finding binders for a new therapeutic target, such as the SARS-CoV-2 main protease or an oncology target, practitioners now screen make-on-demand libraries of a very large number of synthesizable molecules~\citep{lyu2019ultralarge, gorgulla2020opensource} where even a single target campaign routinely triages $10^{6}$ candidates. At this scale, retraining and candidate scans can dominate the selection loop when oracle evaluations are fast. Thus, these two costs make the original GNN-PE impractical at the scale we target, where $n$ can reach $10^{6}$ candidate molecules.

(i) Adaptation cost:
$\boldsymbol{\theta}$ is retrained from random initialization every episode, and both training and eq. \eqref{eq:sigmadiag} operate on all $p$ parameters.

(ii) Scan cost: The exploration and elimination steps in eq. \eqref{eq:explore}--\eqref{eq:eliminate} require $\hat{\mu}$ and $\hat{\sigma}$ for every $G\in\mathcal{G}_{e}$, i.e.\ $O(n)$ forward and gradient evaluations per round, each of cost $O(p)$, with $O(np)$ memory to cache the features $\mathbf{g}(G)$. Because both the time and the memory of these operations scale with the product $np$, GNN-PE becomes impractical precisely in the regime virtual screening demands.

These complementary bottlenecks motivate \alg which reduces adaptation in parameter space and acquisition in graph space, enabling uncertainty-guided molecular screening over substantially larger candidate pools.

\section{Our Method}\label{sec:alg}

\alg retains the exploration--elimination structure of GNN-PE. Warm-starting reuses fitted parameters across episodes, and optional parameter-efficient tuning reduces the dimension of the stored gradient features (Section~\ref{sec:param}). Graph-domain compression reduces the number of network evaluations in a scan (Section~\ref{sec:scan}).

\subsection{Parameter-Space Compression}
\label{sec:param}

This axis targets the parameter count $p$ which reuses the reward model across episodes and confines both training and uncertainty estimation to a small trainable subnetwork.

\noindent\textbf{Warm-start fine-tuning.} 
Instead of re-initializing at every episode, \alg carries the parameters forward, $\boldsymbol{\theta}_{e}^{(0)}\leftarrow\boldsymbol{\theta}_{e-1}^{(J)}$, and performs $J_{\mathrm{ft}}\ll J_{\mathrm{scratch}}$ gradient steps on the accumulated data $\mathcal{D}_{e}=\{(G_{i},y_{i})\}_{i\le t}$ with the loss
\begin{equation}
\mathcal{L}(\boldsymbol{\theta})=\sum_{(G_i,y_i)\in\mathcal{D}_e}\!\!
\bigl(f_{\mathrm{GNN}}(G_i;\boldsymbol{\theta})-y_i\bigr)^2.
\label{eq:loss}
\end{equation}
The optimizer state is reused across episodes, so representations learned early are not discarded.

\noindent\textbf{Parameter-efficient adaptation.} 
We further restrict adaptation to a small trainable subset $S\subset\{1,\dots,p\}$ with $s:=|S|\ll p$, freezing $\boldsymbol{\theta}_{\bar{S}}$ at initialization. For \textsc{LoRA}, each hidden weight matrix is reparameterized as
\begin{equation*}
\mathbf{W}^{(l)}=\mathbf{W}^{(l)}_{0}
+\tfrac{\alpha}{r}\,\mathbf{B}^{(l)}\mathbf{A}^{(l)},
\quad
\mathbf{A}^{(l)}\!\in\!\mathbb{R}^{r\times m_{\mathrm{in}}},\;
\mathbf{B}^{(l)}\!\in\!\mathbb{R}^{m_{\mathrm{out}}\times r},
\end{equation*}
with $r\ll m$. The trainable set is $S=\bigl\{\mathbf{A}^{(l)},\mathbf{B}^{(l)}\bigr\}_{l\le L}\cup\{\mathbf{W}^{(L+1)}\}$, so that $s=\sum_{l}r\,(m_{\mathrm{in}}^{(l)}+m_{\mathrm{out}}^{(l)})+(m+1)$. A \textsc{Last-Layer} variant keeps only the scalar head $\mathbf{W}^{(L+1)}$ trainable ($s=m+1$), recovering a neural-linear model.

\noindent\textbf{Compressed Uncertainty.}
The essential point is that the same subset is used for uncertainty quantification because $\boldsymbol{\theta}_{\bar S}$ is frozen: the gradient of the frozen network $f_{\mathrm{GNN}}(\cdot;\boldsymbol{\theta}_{0})$ is taken only with respect to $\boldsymbol{\theta}_{S}$,
\begin{equation}
\mathbf{g}_{S}(G):=\nabla_{\boldsymbol{\theta}_{S}}
f_{\mathrm{GNN}}(G;\boldsymbol{\theta}_{0})\in\mathbb{R}^{s},
\qquad
\mathbf{u}^{S}_{t}\in\mathbb{R}^{s},
\label{eq:gS}
\end{equation}
and eq. \eqref{eq:sigmadiag} is evaluated in $s$ instead of $p$ dimensions,
\begin{equation}
\hat{\sigma}^{2}_{t}(G)=\frac{1}{m}\sum_{j\in S}
\frac{[\mathbf{g}_{S}(G)]_{j}^{2}}{[\mathbf{u}^{S}_{t}]_{j}} .
\label{eq:sigmaS}
\end{equation}
This is the same diagonal-NTK Gaussian posterior restricted to a parameter subnetwork. Given the gradient features, the diagonal variance calculation and the storage per feature vector scale with $s$ instead of $p$. Computing the features still requires network evaluation. With the architecture used in our experiments, this shrinks the uncertainty dimension from $p\approx1.06\times10^{6}$ to $s\approx2.6\times10^{4}$ at rank $r=8$ (a $41\times$ reduction), and to $s=m+1=1{,}025$ for \textsc{Last-Layer} (a $1035\times$ reduction), one to three orders of magnitude.

\noindent\textbf{Initialization of the adapters.}
With the standard LoRA initialization $\mathbf{B}=\mathbf{0}$, $\partial f_{\mathrm{GNN}}/\partial\mathbf{A}=\mathbf{0}$ at $\boldsymbol{\theta}_0$. The fixed uncertainty features in eq.~\eqref{eq:gS} therefore omit the $\mathbf{A}$ coordinates throughout screening. We initialize both factors with small nonzero entries to avoid this structural zero.

\subsection{Graph-Domain Compression}
\label{sec:scan}

This axis targets the pool size $n$. Instead of scoring all candidates every round, \alg scores a small set of graph-space representatives and copies their estimates to the rest.

\noindent\textbf{Graph-space similarity.}
Let $\phi_{h}(G)$ be the Weisfeiler--Lehman (WL) subtree feature-count vector of $G$ after $h$ relabeling iterations, and let $\mathbf{X}\in\mathbb{R}^{n\times D}$ stack the $\ell_{2}$-normalized $\phi_{h}(G_{i})$ as sparse rows. The normalized WL kernel is
\begin{equation}
\mathbf{K}=\mathbf{X}\mathbf{X}^{\!\top},
\qquad
K_{ij}=\frac{\langle\phi_{h}(G_{i}),\phi_{h}(G_{j})\rangle}
{\sqrt{\langle\phi_i,\phi_i\rangle\langle\phi_j,\phi_j\rangle}},
\label{eq:wl}
\end{equation}
with unit diagonal. Importantly, $\mathbf{K}$ is defined purely in graph space: it does not require any learned embedding and is fixed across rounds.

\noindent\textbf{Representative selection by pivoted Cholesky.}
We select $M\ll n$ representatives $\mathcal{R}=\{p_{1},\dots,p_{M}\}$ by greedy pivoted Cholesky factorization, which chooses the largest residual diagonal at each step. Maintaining a residual diagonal $\mathbf{d}$ (the variance of each graph not yet explained by chosen pivots), initialized $\mathbf{d}^{(0)}=\mathrm{diag}(\mathbf{K})=\mathbf{1}$, at step $s$ we take
\begin{equation}
p_{s}=\arg\max_{i}\,d^{(s-1)}_{i},\quad
\boldsymbol{\ell}_{s}=\frac{\mathbf{K}_{:,p_{s}}-\sum_{u<s}
\boldsymbol{\ell}_{u}[\boldsymbol{\ell}_{u}]_{p_{s}}}{\sqrt{d^{(s-1)}_{p_{s}}}},
\label{eq:pivchol}
\end{equation}
followed by the residual update $\mathbf{d}^{(s)}=\mathbf{d}^{(s-1)}-\boldsymbol{\ell}_{s}\odot\boldsymbol{\ell}_{s}$, which removes the variance now explained by $p_{s}$. Because eq. \eqref{eq:pivchol} touches only $\mathrm{diag}(\mathbf{K})$ and $M$ columns, and each column is a single sparse matrix--vector product $\mathbf{K}_{:,p}=\mathbf{X}\mathbf{X}_{p,:}^{\!\top}$, the factorization is matrix-free: the dense $n\times n$ kernel is never formed. This reduces memory from $O(n^{2})$ to $O(\mathrm{nnz}(\mathbf{X})+nM)$ (the sparse WL features plus the $n\times M$ partial Cholesky factor) and is what makes million-molecule screening tractable.

\noindent\textbf{Approximating the scans.}
Each graph is assigned to its nearest representative under the kernel metric,
\begin{equation}
\rho(G)=\arg\min_{G'\in\mathcal{R}}
\bigl(k(G,G)+k(G',G')-2k(G,G')\bigr),
\label{eq:assign}
\end{equation}
computed once. During the bandit loop we evaluate the GNN only on $\mathcal{R}$ and propagate,
\begin{equation}
\tilde{\mu}_{t}(G)=\hat{\mu}_{t}(\rho(G)),
\qquad
\tilde{\sigma}_{t}(G)=\hat{\sigma}_{t}(\rho(G)),
\label{eq:propagate}
\end{equation}
substituting $(\tilde{\mu},\tilde{\sigma})$ for $(\hat{\mu},\hat{\sigma})$ in the exploration step in eq. \eqref{eq:explore} and the elimination step in eq. \eqref{eq:eliminate}. The per-round scan therefore costs $M$ instead of $|\mathcal{G}_{e}|$ network evaluations. The approximation can be applied to the exploration step, to the elimination step, or to both. We ablate this choice in the experiments, since the two operations are not equally tolerant of approximation.

With both approximations enabled, all molecules assigned to a representative share a mean and uncertainty, so elimination retains or discards whole clusters. During uncertainty-driven exploration, we draw uniformly among the unqueried active molecules with maximum propagated uncertainty, observe the selected molecule's reward, and train on that molecule. A cluster may yield several distinct queried molecules. The index covers the full library, while decisions resolve at most $M$ representative scores. The propagated intervals need not cover individual molecular rewards, so GNN-PE's confidence and regret guarantees do not transfer to \alg.

\subsection{The \alg Algorithm}
\label{sec:algorithm}

\begin{algorithm}[t]
\caption{\alg}
\label{alg:egnnpe}
{\bf Input:}
Graph pool $\mathcal{G}$, horizon $T$, width $m$, regularization $\lambda$,
exploration coefficient $\beta$, slack $\epsilon$, WL depth $h$,
number of representatives $M$, PEFT rank $r$, fine-tune steps $J_{\mathrm{ft}}$.
\begin{algorithmic}[1]
\STATE Build sparse WL features $\mathbf{X}$ for $\mathcal{G}$ by eq.~\eqref{eq:wl}.
\STATE $\mathcal{R}\leftarrow$ matrix-free pivoted Cholesky on
       $\mathbf{K}=\mathbf{X}\mathbf{X}^{\!\top}$ by eq.~\eqref{eq:pivchol}.
\STATE Assign $\rho(G)$ for all $G\in\mathcal{G}$ by eq.~\eqref{eq:assign}.
\STATE Initialize $\boldsymbol{\theta}_{0}$. Apply PEFT to obtain trainable set
       $S$, freeze $\boldsymbol{\theta}_{\bar S}$.
\STATE $\mathbf{u}^{S}\leftarrow\lambda\mathbf{1}_{s}$,
       $\mathcal{G}_{1}\leftarrow\mathcal{G}$,
       $\boldsymbol{\theta}\leftarrow\boldsymbol{\theta}_{0}$,
       $\mathcal{D}\leftarrow\emptyset$.
\FOR{each episode $e=1,2,\dots$}
  \FOR{each step $t=1,\dots,T_{e}$}
    \STATE Evaluate $\hat{\mu}(G),\hat{\sigma}(G)$ by eq.~\eqref{eq:mu},
           \eqref{eq:sigmaS} only for $G\in\mathcal{R}$.
    \STATE Propagate $\tilde{\mu},\tilde{\sigma}$ to $\mathcal{G}_{e}$ by
           eq.~\eqref{eq:propagate}.
    \STATE Draw $G_t$ uniformly from the unqueried candidates in $\mathcal{G}_e$ with the highest assigned uncertainty. \hfill $\triangleright$ exploration, eq.~\eqref{eq:explore}
    \STATE Observe $y_{t}=f^{*}(G_{t})+\varepsilon_{t}$,
           $\mathcal{D}\leftarrow\mathcal{D}\cup\{(G_{t},y_{t})\}$.
    \STATE $\mathbf{u}^{S}\leftarrow\mathbf{u}^{S}
           +\mathbf{g}_{S}(G_{t})\odot\mathbf{g}_{S}(G_{t})/m$.
  \ENDFOR
  \STATE Warm-start update: $J_{\mathrm{ft}}$ gradient steps on
         eq.~\eqref{eq:loss}, updating $\boldsymbol{\theta}_{S}$ only.
  \STATE $\mathcal{G}_{e+1}\leftarrow\bigl\{G\in\mathcal{G}_{e}:
         \tilde{\mu}(G)+\beta\tilde{\sigma}(G)+2\epsilon\ge
         \max_{G'\in\mathcal{G}_e}[\tilde{\mu}(G')-\beta\tilde{\sigma}(G')]\bigr\}$
         \hfill $\triangleright$ elimination, eq.~\eqref{eq:eliminate}
\ENDFOR
\end{algorithmic}
{\bf Output:} $\hat{G}=G_{t^\star}$ and the acquired set $\{(G_t,y_t)\}_{t=1}^{T}$, where $t^\star\in\arg\max_{1\le t\le T}y_t$.
\end{algorithm}
Algorithm~\ref{alg:egnnpe} shows our proposed algorithm, \alg. Steps 1--3 are a one-time preprocessing pass that builds the sparse WL features, selects $M$ representatives by matrix-free pivoted Cholesky, and maps every candidate to its nearest representative. This pass never queries the reward oracle, so its cost is paid once and amortized over all $T$ rounds. Step 4 applies PEFT to the initialized network, fixing the trainable set $S$ and freezing the remainder. Within an episode, the learner scores only the $M$ representatives (step 8), propagates their posterior mean and standard deviation to $\mathcal{G}_{e}$ (step 9), selects uniformly among the unqueried candidates with maximum propagated uncertainty (step 10), and updates the compressed precision vector with the selected candidate's elementwise squared gradient features (step 12). Each episode ends with warm-start fine-tuning of $\boldsymbol{\theta}_{S}$ (step 14) and the elimination step (step 15). \alg thus retains the exploration--elimination structure of GNN-PE but changes which candidates are scored and which parameters carry the gradient. Table~\ref{tab:novelty} summarizes these changes and the bottleneck each removes.

\begin{table}[!htbp]
\centering\small
\caption{Technical novelties of \alg compared to GNN-PE for working with the million-level drug virtual screening: $p$ parameters, $s\!\ll\!p$ trainable,
$n$ pool size, $M\!\ll\! n$ representatives.}
\label{tab:novelty}
\begin{tabularx}{\columnwidth}{@{}Y{1.05}Y{0.70}Y{1.00}@{}}
\toprule
\textbf{Component} & \textbf{GNN-PE} & \textbf{\alg} \\
\midrule
Adaptation & scratch retrain per episode & warm-start fine-tune \\
Trainable set & all $p$ & all $p$ or $s$ (LoRA / head) \\
Uncertainty dimension & $p$ & $s$ \,eq.~\eqref{eq:sigmaS} \\
 Adapter initialization &  --- & $\mathbf{A},\mathbf{B}$ small nonzero \\
Candidate scan & all $n$ per round & $M$ representatives \\
WL index construction &  --- &  matrix-free (eq.~\ref{eq:pivchol}) \\
\bottomrule
\end{tabularx}
\end{table}

Table~\ref{tab:complexity} summarizes per-round costs. GNN-PE requires $O(np)$ scan time and feature storage. \alg evaluates the full network on $M$ representatives and propagates their scores to $n$ candidates, giving $O(Mp+n)$ scan time. Scan features for the $s$ trainable parameters require $O(Ms)$ memory. Gradients of queried molecules are also cached for precision updates.

\begin{table}[!htbp]
\centering\small
\caption{Complexity analysis of \alg.}
\label{tab:complexity}
\begin{tabular}{@{}lcc@{}}
\toprule
\textbf{Metrics} & \textbf{GNN-PE} & \textbf{\alg} \\
\midrule
Scan time & $O(np)$ & $O(Mp+n)$ \\
Scan gradient storage & $O(np)$ & $O(Ms)$ \\
Precision vector store & $O(p)$ & $O(s)$ \\
Index-build memory & --- & $O(\mathrm{nnz}(\mathbf{X})+nM)$ \\
\bottomrule
\end{tabular}
\end{table}

\section{Experiments}
We design our experiments around the following three research questions (RQs):

\begin{itemize}[leftmargin=*]
\item \textbf{RQ1}: Can \alg scale to million molecules?
\item \textbf{RQ2}: Can \alg achieve stable time and memory efficiency?
\item \textbf{RQ3}: Can \alg identify high-value candidates under limited time and evaluation budgets?
\end{itemize}

We additionally evaluate the decision quality of \alg on QM9 and ZINC and report further ablation studies in Appendix~\ref{sec:additional_experiments}.

\subsection{Datasets and Experimental Setup}
\subsubsection{Datasets and Evaluation Protocol}
\label{sec:dataseteval}

For the million-scale evaluation, we use the DrugImprover dataset~\citep{liu2023drugimprover,liu2025drugimprovergpt}. This dataset consists of curated and orderable subsets of the ZINC15 \cite{sterling2015zinc} compound library, where 1 million quickly shippable or in-stock molecules were chosen per target for structure-based drug discovery. The dataset includes raw docking scores (via OpenEye FRED \cite{mcgann2011fred}) for 24 SARS-CoV-2 proteins (e.g., 3CLPro, RDRP, PLPro) and 5 human cancer-related targets (e.g., 6T2W, RTCB, WRN). We use two cancer proteins, 6T2W and RTCB, and one SARS-CoV-2 protease target 3CLPro from the available targets. We used RDKit to convert each SMILES string of the dataset into a molecular graph (each target contains $|G|=1{,}000{,}000$ ligands), with atoms as nodes and chemical bonds as edges.

We normalized and transformed the raw docking score so that a higher reward corresponds to more favorable predicted binding. For each feasible method, we record all $T=300$ queries. Figure~\ref{fig:hit_discovery_time} counts hits in the first 300\,s of screening in those runs, whereas Table~\ref{tab:egnn_runtime_memory} reports the time for all 300 queries. Oracle rewards are retrieved from precomputed docking scores. Our primary evaluation metrics are computed over the set of distinct hits recovered, where hits are defined as the top $1\%$ and $5\%$ of the full candidate library by docking score.

In addition to screening effectiveness, we evaluate the computational efficiency of each method on the 3CLPro, RTCB, and 6T2W libraries. We measure the runtime required for molecular embedding construction, model updating, candidate selection, and the complete screening procedure, with one-time preprocessing and subsequent screening measured separately. Memory efficiency is measured using peak allocated CUDA memory. In our experiments, we used $M=1,000$ pivoted-Cholesky representatives, $J=20$ gradient steps per fine-tuning update, and WL kernel depth $h=2$. All experiments are conducted on a single NVIDIA A100 GPU with 80\,GB of memory. We released our code on GitHub\footnote{\url{https://github.com/ZakSiam/ScaleGNN-PE}}.

\subsubsection{Baselines}

We compare \alg against random (uniform random selection), GP-based baselines including GP-TS (Thompson sampling), GP-EI (expected improvement) and GP-UCB (upper confidence bound). We have also evaluated on Graph Neural Bandit-based baselines including GNN-PE, GNN-UCB, GNN-SS. Detailed architectural choices and hyperparameter settings for each method are provided in Appendix \ref{app:exp_set}.

\begin{table}[t]
\centering
\caption{Comparison of bandit methods for million-molecule screening.
PE denotes confidence-based phased elimination.}
\label{tab:million_scale}
\small
\setlength{\tabcolsep}{3.5pt}
\begin{tabular}{@{}llllc@{}}
\toprule
\textbf{Method}
& \textbf{Model}
& \textbf{Input}
& \textbf{Selection}
& \textbf{Scales to million} \\
\midrule
Random  & Model-free & Any type    & Uniform & \checkmark \\
GP-UCB  & GP   & Vector & UCB     & \checkmark \\
GP-EI   & GP   & Vector & EI      & \checkmark \\
GP-TS   & GP   & Vector & TS      & \checkmark \\
GNN-PE  & GNN  & Graph  & PE      & $\times$ \\
GNN-UCB & GNN  & Graph  & UCB     & $\times$ \\
GNN-SS  & GNN  & Graph  & UCB     & \checkmark \\
\alg
        & GNN  & Graph  & PE      & \checkmark \\
\bottomrule
\end{tabular}
\end{table}

\subsection{Experimental Results}
\subsubsection{RQ1: Scaling to Million Molecules}
We first evaluate whether each bandit method can execute on a candidate library containing one million molecules. All methods are tested on the same hardware under the experimental settings described in Section~\ref{sec:dataseteval}. A method is considered million-scale feasible if it completes the screening procedure with $T=300$ evaluations without exceeding the available GPU memory. As shown in Table~\ref{tab:million_scale}, the original GNN-PE and GNN-UCB could not scale to the one-million-molecule candidate pool because their full-pool uncertainty and acquisition computations resulted in CUDA out-of-memory errors. In contrast, GNN-SS and \alg successfully completed the million-scale experiments. On 3CLPro with $10^4$ molecules, GNN-PE takes 9.7\,s per round and 39.6\,GB. GNN-PE and GNN-UCB exhaust memory from $10^5$ molecules, while \alg remains feasible at $10^4$, $10^5$ and $10^6$ molecules. At $10^6$, full-scan LoRA exhausts memory and full-scan last-layer tuning takes 1,237\,s per round (4.3\,GB). With 1,000 representatives, Full takes 0.57\,s (5.0\,GB) and last-layer tuning takes 0.83\,s (0.03\,GB) per round. These results show that \alg makes the phased-elimination framework operational at the million-molecule scale. Runtime, memory consumption, and screening
effectiveness are examined separately in RQ2 and RQ3 (Table ~\ref{tab:egnn_runtime_memory}).

\subsubsection{RQ2: Time and Memory Efficiency}

Table~\ref{tab:egnn_runtime_memory} compares the runtime and peak allocated CUDA
memory of the methods that successfully scale to the million-molecule setting.

\noindent\textbf{Cache Construction}
For the GP baselines in Table~\ref{tab:egnn_runtime_memory}, we precompute a fixed molecular embedding matrix once for each target and reuse it across GP-UCB, GP-EI, GP-TS, and all random seeds. A randomly initialized GNN encoder with fixed parameters is applied to every molecule to obtain a 128-dimensional representation. The resulting $N\times128$ embedding matrix is standardized feature-wise and stored as a dense NumPy array. Because the encoder is frozen and independent of the observed rewards, this cache does not change during bandit optimization.

For \alg, we instead precompute a representative-based scan index. We first construct normalized sparse Weisfeiler--Lehman features $\mathbf{X}$ and define the implicit kernel $\mathbf{K}=\mathbf{X}\mathbf{X}^{\top}$. Matrix-free pivoted Cholesky is then used to select $M=1{,}000$ representative molecules without explicitly forming the full $N\times N$ kernel. Each molecule is assigned to its most similar representative under the WL kernel, and the cache stores only the representative indices and the length-$N$ assignment vector. During screening, \alg evaluates the representatives rather than repeatedly scanning all one million molecules.

Both caches are constructed once per target and reused across all 10 seeds. The GP embedding cache requires approximately 9 minutes per target, while the \alg scan-index cache requires 4.07\,min on 3CLPro, 4.28\,min on RTCB and 4.33\,min on 6T2W, with both pivoted Cholesky and representative assignment on the GPU. The Cholesky step takes 4.4\,s on the GPU and 389\,s on the CPU. For every reported hit-count comparison, the 95\% confidence interval for the paired difference between the CPU and GPU implementations includes zero. The index can be reused across campaigns that share the same candidate library, WL features, and index settings. These one-time preprocessing costs are reported separately from the screening runtimes.

With preprocessing caches available, \alg completes the $T=300$ screening
procedure substantially faster than the GP baselines. Across the three targets, 300 screening rounds take about 2.9--5.1\,min for \alg, 12.8\,min for GNN-SS, and 15\,min for the GP baselines using frozen GNN embeddings when one-time preprocessing is excluded. Including preprocessing, a single campaign takes about 6.9--9.2\,min for \alg and 24\,min for the GP baselines. GNN-SS builds no preprocessing cache in our experiments, so its single-campaign time is also 12.8\,min; \alg therefore completes a full campaign, index construction included, $1.4$--$1.8\times$ faster than GNN-SS, and in seven of nine configurations in less time than the GP embedding cache alone requires. Relative to the GP baselines, \alg achieves a speedup of about $2.9$--$5.4\times$ during screening and $2.6$--$3.5\times$ when preprocessing is included.
\alg also substantially reduces GPU-memory consumption. Compared with the
$9.89$\,GB peak CUDA allocation of the GP baselines, full fine-tuning uses
approximately $1.9$--$2.0\times$ less memory, LoRA uses $66$--$71\times$ less
memory, and last-layer fine-tuning uses approximately $330\times$ less memory,
reducing the peak footprint to $0.03$\,GB during screening with a prepared index. For per-query compute time $c$ and oracle latency $L$ in seconds, serial throughput is approximately $3600/(c+L)$ queries per hour. With $c\approx0.6$, $2.6$ and $3.1$\,s for \alg, GNN-SS and GP-UCB, \alg permits about 2,250, 340 and 59 queries per hour at $L=1$, 10 and 60\,s. Its throughput is about \(2.3\times\) that of GNN-SS and \(2.6\times\) that of GP-UCB at 1 s, about \(1.2\times\) at 10\,s and only 3--4\% higher at 60\,s. Its memory advantage persists when oracle costs dominate.

  \begin{table}[t]
  \centering
  \caption{Runtime and peak allocated CUDA memory on the 3CLPro, RTCB and 6T2W
  million-molecule datasets. Times cover 300 queries. Screening excludes preprocessing and the
  single-campaign total includes one build. Values are means across 10 random seeds with
  95\% confidence intervals in brackets; CUDA allocation is deterministic across
  seeds and is reported as a point value.
  $^{\star}$ GNN-SS builds no cache. GPU memory is peak
  screening allocation. \alg rows use the uniform within-cluster draw of
  Section~\ref{sec:scan}, the configuration reported in Figure~\ref{fig:hit_discovery_time}.}
  \label{tab:egnn_runtime_memory}
  \resizebox{\columnwidth}{!}{
  \begin{tabular}{llrrr}
  \toprule
  \textbf{Target} & \textbf{Method} &
  \textbf{Screening (min)} & \textbf{Total (min)} & \textbf{CUDA (GB)} \\
  \midrule
  3CLPro
  & GP-UCB      & 15.33 {\scriptsize [15.26, 15.40]} & 24.52 {\scriptsize [24.45, 24.59]} & 9.89 \\
  & GP-EI       & 15.37 {\scriptsize [15.24, 15.50]} & 24.56 {\scriptsize [24.43, 24.69]} & 9.89 \\
  & GP-TS       & 15.00 {\scriptsize [14.92, 15.09]} & 24.19 {\scriptsize [24.11, 24.28]} & 9.89 \\
  & GNN-SS      & 12.80 {\scriptsize [12.51, 13.10]}$^{\star}$ & 12.80 {\scriptsize [12.51, 13.10]}$^{\star}$ & 0.21 \\
  & \alg (Full) &  2.87 {\scriptsize [2.83, 2.91]}   & 6.94 {\scriptsize [6.90, 6.97]} & 4.98 \\
  & \alg (Last) &  4.13 {\scriptsize [2.56, 5.71]}   & 8.20 {\scriptsize [6.62, 9.78]} & 0.03 \\
  & \alg (LoRA) &  5.13 {\scriptsize [3.82, 6.44]}   & 9.20 {\scriptsize [7.88, 10.50]} & 0.14 \\
  \midrule
  RTCB
  & GP-UCB      & 14.91 {\scriptsize [14.79, 15.02]} & 23.99 {\scriptsize [23.87, 24.10]} & 9.89 \\
  & GP-EI       & 15.23 {\scriptsize [15.05, 15.41]} & 24.31 {\scriptsize [24.13, 24.49]} & 9.89 \\
  & GP-TS       & 14.96 {\scriptsize [14.84, 15.08]} & 24.04 {\scriptsize [23.92, 24.16]} & 9.89 \\
  & GNN-SS      & 12.74 {\scriptsize [12.48, 13.01]}$^{\star}$ & 12.74 {\scriptsize [12.48, 13.01]}$^{\star}$ & 0.21 \\
  & \alg (Full) &  3.73 {\scriptsize [3.42, 4.05]}   & 8.01 {\scriptsize [7.70, 8.32]} & 5.16 \\
  & \alg (Last) &  3.58 {\scriptsize [3.43, 3.73]}   & 7.86 {\scriptsize [7.71, 8.01]} & 0.03 \\
  & \alg (LoRA) &  4.91 {\scriptsize [4.23, 5.60]}   & 9.19 {\scriptsize [8.51, 9.88]} & 0.15 \\
  \midrule
  6T2W
  & GP-UCB      & 14.96 {\scriptsize [14.81, 15.12]} & 24.08 {\scriptsize [23.93, 24.24]} & 9.89 \\
  & GP-EI       & 15.32 {\scriptsize [15.20, 15.45]} & 24.44 {\scriptsize [24.32, 24.57]} & 9.89 \\
  & GP-TS       & 14.96 {\scriptsize [14.83, 15.09]} & 24.07 {\scriptsize [23.94, 24.20]} & 9.89 \\
  & GNN-SS      & 12.75 {\scriptsize [12.62, 12.87]}$^{\star}$ & 12.75 {\scriptsize [12.62, 12.87]}$^{\star}$ & 0.21 \\
  & \alg (Full) &  3.40 {\scriptsize [2.99, 3.82]}   & 7.74 {\scriptsize [7.32, 8.15]} & 5.17 \\
  & \alg (Last) &  3.31 {\scriptsize [3.09, 3.53]}   & 7.64 {\scriptsize [7.42, 7.86]} & 0.03 \\
  & \alg (LoRA) &  4.63 {\scriptsize [4.12, 5.15]}   & 8.96 {\scriptsize [8.45, 9.48]} & 0.15 \\
  \bottomrule
  \end{tabular}
  }
  \end{table}

\subsubsection{RQ3: Finding best candidate in limited time}

\begin{figure*}[!htbp]
    \centering
    \begin{subfigure}[t]{0.48\textwidth}
        \centering
        \includegraphics[width=\linewidth]
        {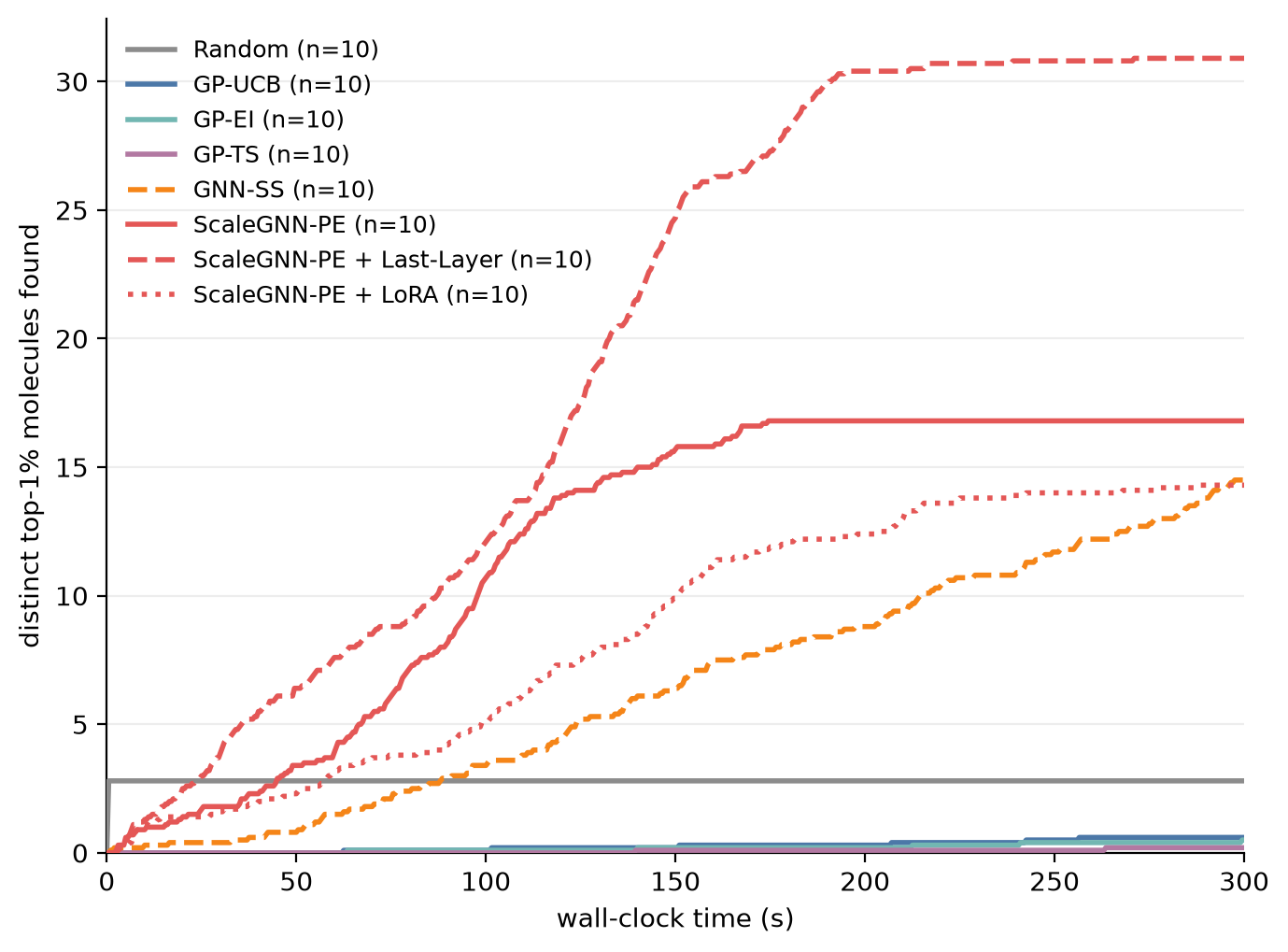}
        \caption{3CLPro, top-$1\%$.}
        \label{fig:3clpro_top01_time}
    \end{subfigure}
    \hfill
    \begin{subfigure}[t]{0.48\textwidth}
        \centering
        \includegraphics[width=\linewidth]
        {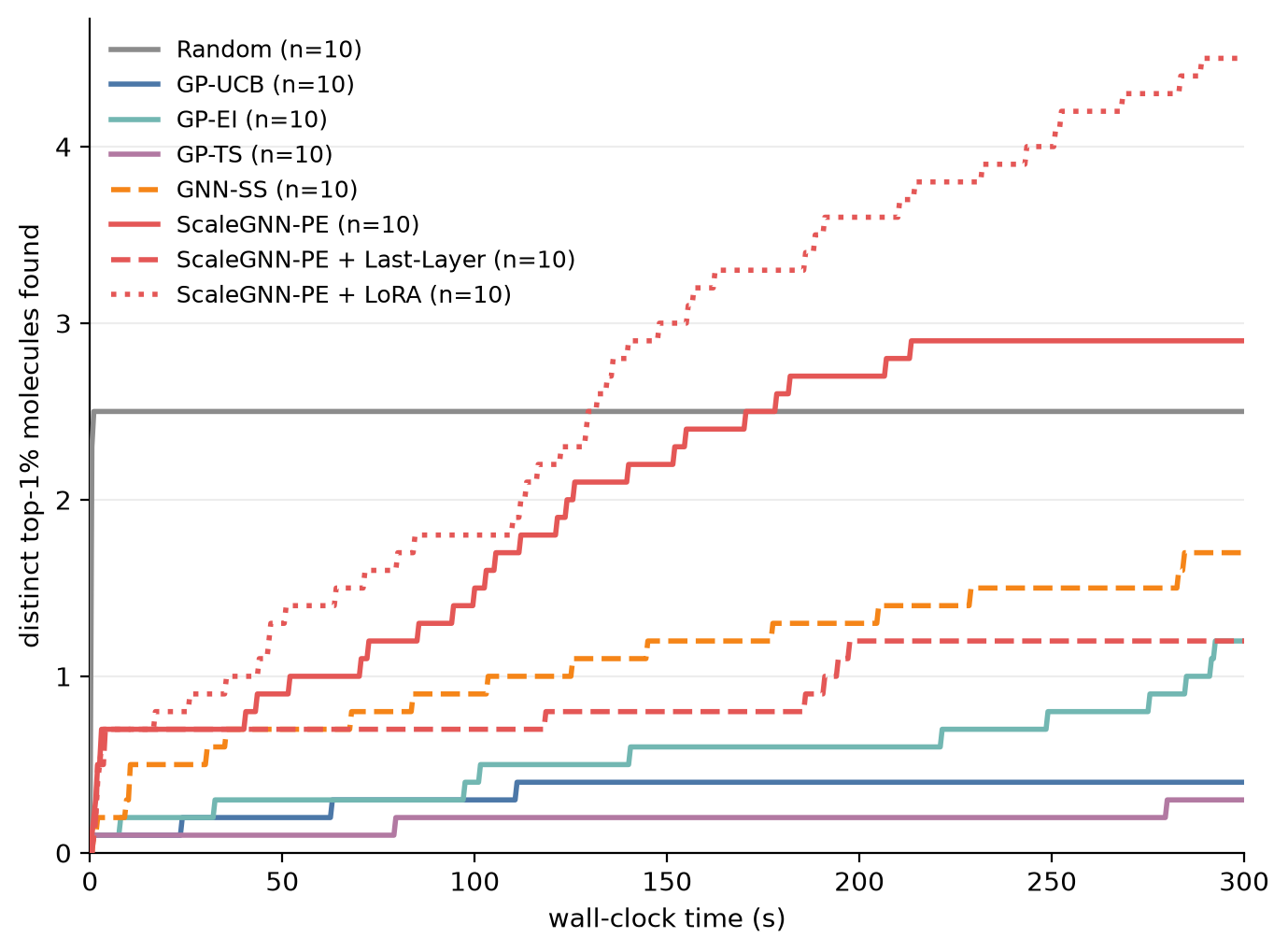}
        \caption{RTCB, top-$1\%$.}
        \label{fig:rtcb_top01_time}
    \end{subfigure}
    \hfill
    \begin{subfigure}[t]{0.48\textwidth}
        \centering
        \includegraphics[width=\linewidth]
        {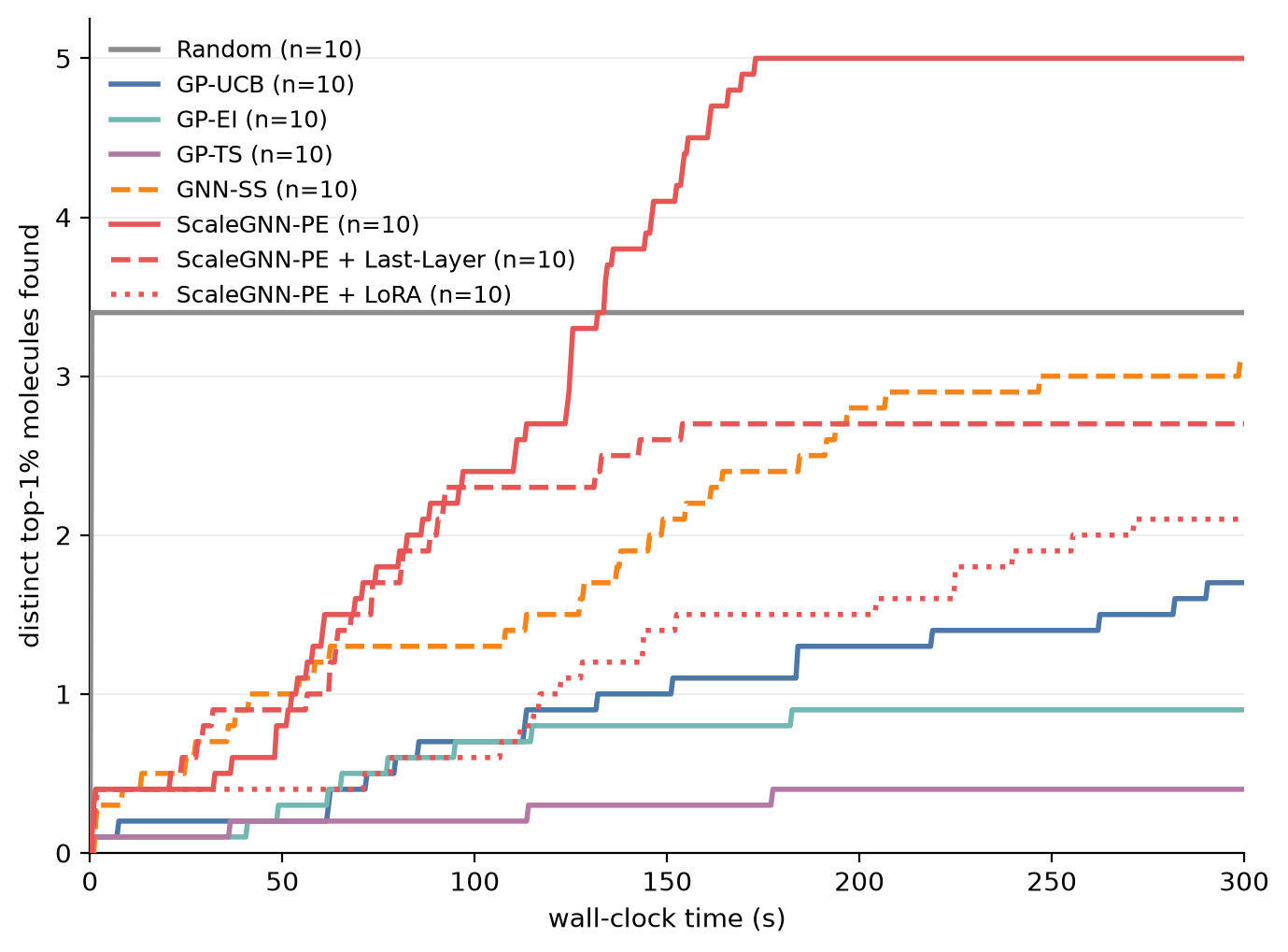}
        \caption{6T2W, top-$1\%$.}
        \label{fig:6t2w_top01_time}
    \end{subfigure}
\hfill
    \begin{subfigure}[t]{0.48\textwidth}
        \centering
        \includegraphics[width=\linewidth]
        {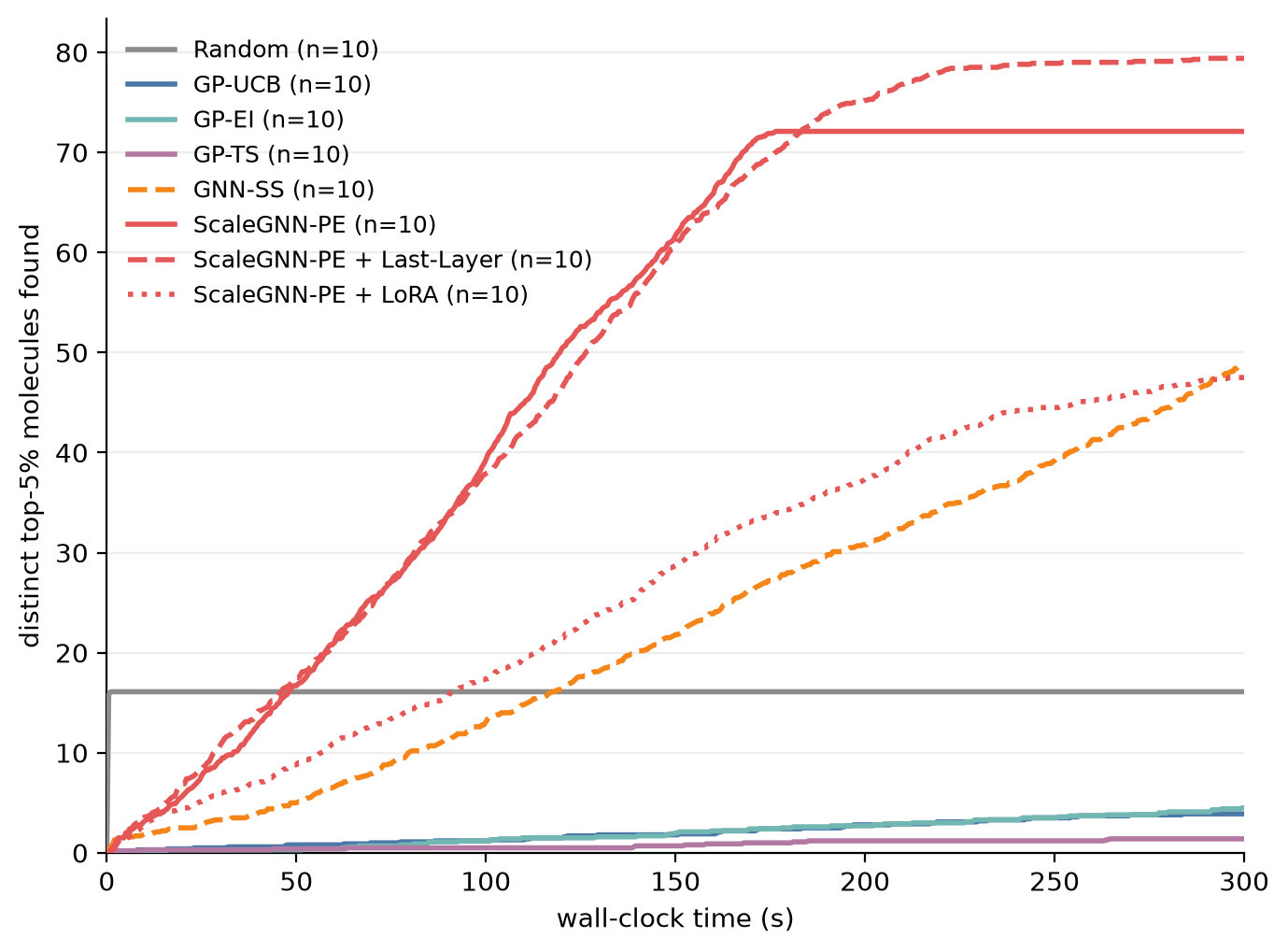}
        \caption{3CLPro, top-$5\%$.}
        \label{fig:3clpro_top05_time}
    \end{subfigure}
    \hfill
    \begin{subfigure}[t]{0.48\textwidth}
        \centering
        \includegraphics[width=\linewidth]
        {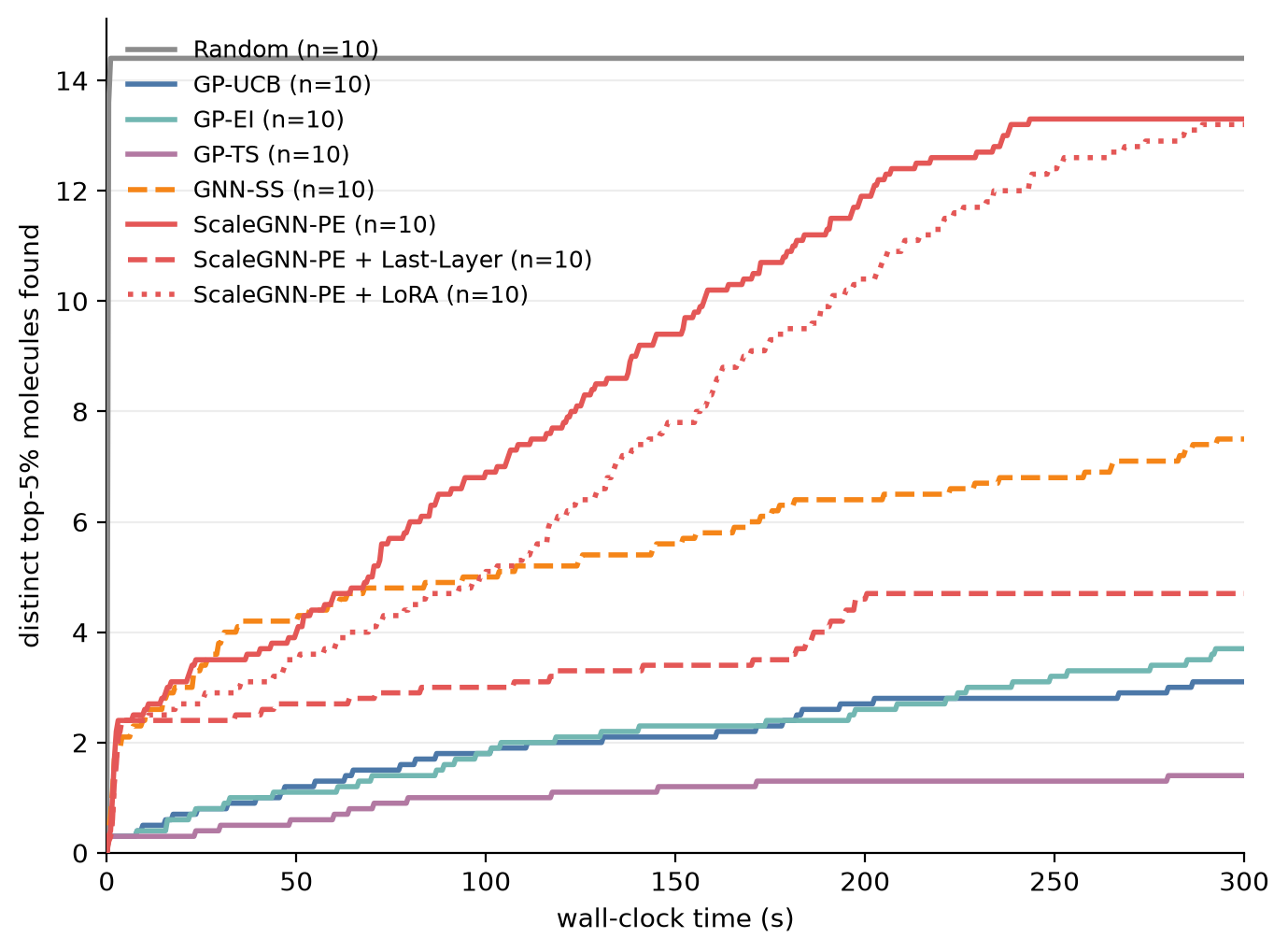}
        \caption{RTCB, top-$5\%$.}
        \label{fig:rtcb_top05_time}
    \end{subfigure}
    \hfill
    \begin{subfigure}[t]{0.48\textwidth}
        \centering
        \includegraphics[width=\linewidth]
        {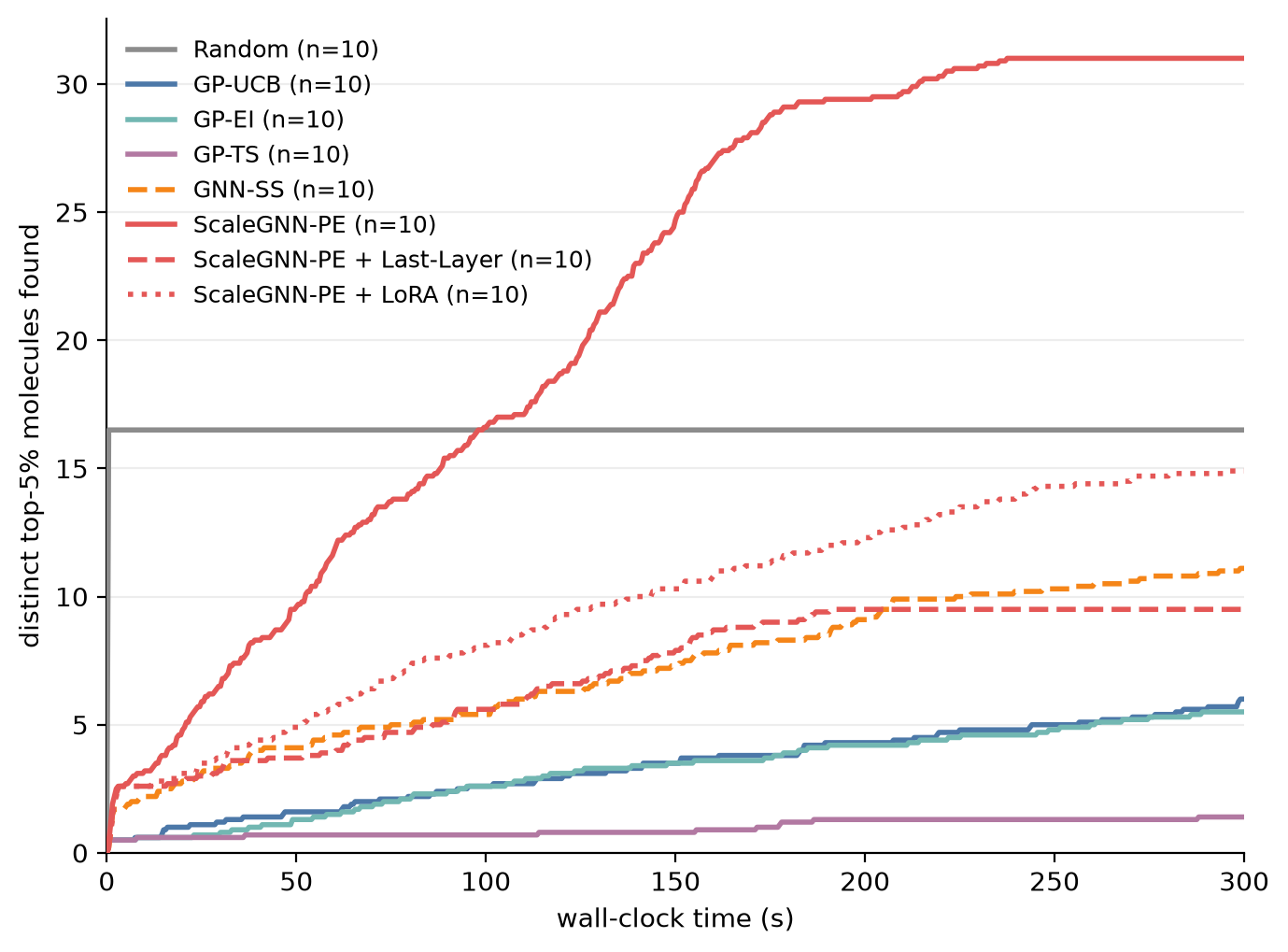}
        \caption{6T2W, top-$5\%$.}
        \label{fig:6t2w_top05_time}
    \end{subfigure}

    \caption{Discovery of distinct high-scoring molecules under a fixed wall-clock budget. Panels (a)--(c) show top-1\% hits and panels (d)--(f) show top-5\% hits on 3CLPro, RTCB, and 6T2W, respectively, within each group. Higher values indicate more efficient hit discovery. Screening time excludes one-time preprocessing and oracle evaluation costs. Rewards are retrieved from precomputed docking scores. Curves show the mean over 10 random seeds.} 
    \Description{Six plots show mean distinct hits versus screening time. Panels (a) through (c) show top-one-percent hits and panels (d) through (f) show top-five-percent hits. Within each group the targets are 3CLPro, RTCB, and 6T2W.}
    \label{fig:hit_discovery_time}
\end{figure*}

  In practical drug screening, the time available to find high-value candidates is limited. We therefore report the
  number of distinct top-$1\%$ and top-$5\%$ molecules discovered as a function of wall-clock time
  in Figure~\ref{fig:hit_discovery_time}.

  On 3CLPro, docking scores are ordered in file blocks. The lowest-index member of a cluster is a top-5\%
  hit 60\% of the time, compared with 18\% for a uniformly sampled member. We therefore sample uniformly within each
  selected cluster. Within 300\,s, the mean numbers of distinct top-5\% hits were $72.1$ for Full, $79.4$ for last-layer
  fine-tuning, and $47.5$ for LoRA, versus $48.9$ for GNN-SS, $16.1$ for random, and $\le 4.5$ for the GP baselines using frozen GNN embeddings.

  On 6T2W, at top-$1\%$ full \alg reaches $5.0$ hits by $300$\,s. At top-$5\%$ the
  separation is clearer: full \alg recovers $31.0$ hits, versus
  $16.5$ for random, $14.9$ for LoRA, $11.1$ for GNN-SS, $9.5$ for last-layer, and $6.0$
  for the best GP baseline using frozen GNN embeddings. Notably the variant ranking inverts relative to 3CLPro---full
  \alg is best on 6T2W while last-layer trails---indicating that the most effective
  adaptation strategy is target-dependent.

  RTCB presents a more difficult screening landscape. Full recovers $2.9$ top-1\% hits within 300\,s. At
  top-$5\%$, RTCB remains hard: random ($14.4$)
  slightly exceeds Full ($13.3$; $p=0.34$, Mann--Whitney). Full and LoRA ($13.2$) both exceed
  GNN-SS ($7.5$) and the GP baselines using frozen GNN embeddings ($\le 3.7$). Last-layer gives 4.7 hits. Most top hits lie in one large cluster whose members share an acquisition score.
  
Across 10 seeds, the 95\% confidence interval for the best-performing \alg variant at $300$\,s
    is $[52.7, 106.1]$ on 3CLPro (last-layer), $[7.9, 18.7]$ on RTCB (Full) and $[14.5, 47.5]$ on 6T2W (Full)
    at the top-$5\%$ threshold, and $[16.0, 45.8]$, $[1.1, 7.9]$ and $[1.5, 8.6]$ at top-$1\%$ (last-layer,
    LoRA and Full, respectively).
    
Overall, the time-based results capture screening efficiency when model computation accounts for a
  substantial share of each round. On 3CLPro, RTCB and 6T2W, bandit-guided cluster selection finds 72.1, 13.3 and 31.0
  top-5\% hits versus 51.1, 10.4 and 19.1 with uniform cluster selection. Both policies draw an unqueried member
  uniformly within the chosen cluster. Full is our default across these targets. Under a tighter screening-memory
  budget, LoRA is a reasonable first choice, particularly on RTCB. For a new target, one can compare variants on
  held-out labels from the initial random queries.

\begin{table}[!htbp]
\centering\small
\caption[Effect of representative count with Full fine-tuning.]{Effect
of representative count with Full fine-tuning. The three target columns
give mean top-5\% hits within 300\,s (ten seeds). Time gives the range of mean screening times across targets for 300 queries with a prepared index. GPU gives the largest peak screening allocation across targets.}
\label{tab:rep_sweep}
\begin{tabular}{@{}*{6}{r}@{}}
\toprule
$M$ & 3CLPro & RTCB & 6T2W & min & GB \\
\midrule
250   & 55.4 & 12.7 & 28.8 & 1.0--2.8   & 2.1 \\
500   & 91.5 & 16.9 & 27.6 & 1.7--3.2   & 3.1 \\
1,000 & 72.1 & 13.3 & 31.0 & 2.9--3.7 & 5.2 \\
2,000 & 80.0 & 9.4  & 25.4 & 5.9--8.5   & 9.0 \\
4,000 & 34.6 & 7.3  & 10.0 & 11.5--13.3 & 16.8 \\
\bottomrule
\end{tabular}
\end{table}
  
\subsection[Million-molecule screening checks]{Million-molecule screening checks}
\label{app:screening_checks}

On 3CLPro, RTCB and 6T2W, one-sided Mann--Whitney tests
on Full's top-5\% counts within 300\,s give $p=0.013,0.013,0.009$
against GNN-SS and $p<0.001$, $p<0.001$, $p=0.001$ against the
best GP baseline using frozen GNN embeddings for each target. For top-1\% hits within 300\,s,
GP-UCB with Morgan fingerprints gives 7.5, 0.4 and 0.5, compared
with 16.8, 2.9 and 5.0 for Full. On 3CLPro and RTCB the GP runs using frozen GNN embeddings complete 34--36 rounds in the first 300\,s. Round times
vary: in one timing diagnostic, rounds 6--64 account for about
880\,s of a roughly 920\,s run.

In the same target order, the rank correlations between
a representative's docking score and its cluster-mates' mean score
are 0.71, 0.29 and 0.37, versus 0.01, 0.02 and 0.01 for size-matched
random clusters. WL clusters explain 16.6\%, 6.5\% and 5.3\% of
docking-score variance, versus about 0.1\% for each random partition.

We chose $M=1{,}000$ before the sweep in
Table~\ref{tab:rep_sweep}. Under the time limit, $M=500$ gives
the highest observed mean on 3CLPro and RTCB, and $M=1{,}000$ on
6T2W. At $M=2{,}000$, Full gives 90.0, 14.1 and 32.2 top-5\%
hits after 300 queries. At $M=1{,}000$ and the same query budget,
Full gives 72.1, 13.3 and 31.0, last-layer gives 85.1, 4.7 and
9.5, and LoRA gives 49.4, 14.2 and 14.9.

On 3CLPro, Full recovered 98.5, 72.1 and 107.9 distinct top-5\% hits within 300\,s at WL depths $h=1,2,3$, respectively. We retained the $h=2$ setting across targets.

\section{Conclusion}
In this paper, we proposed \alg, a scalable realization of phased-elimination graph
neural bandits for million-molecule screening. \alg combines episode-to-episode
parameter reuse with representative-based graph-domain approximation to reduce
repeated retraining and exhaustive candidate scanning. Including preprocessing, \alg completes 300 screening rounds $1.4$--$1.8\times$ faster than GNN-SS and $2.6$--$3.5\times$ faster than the GP baselines using frozen GNN embeddings. On the
million-molecule 3CLPro, RTCB, and 6T2W libraries, \alg completes screening
campaigns that drive the original GNN-PE and GNN-UCB out of memory. With full fine-tuning, \alg finds 72.1 distinct top-5\% hits on 3CLPro within 300\,s, about $1.5\times$ the GNN-SS count and $16.0\times$ the count of the best GP baseline using frozen GNN embeddings. Future work will investigate approximation-aware confidence
guarantees and adaptive representative selection to further improve the trade-off
between screening quality and computational efficiency.

\section{Limitations and Ethical Considerations}
\alg relies on representative-based approximation of exploration and elimination, which reduces decision fidelity and does not preserve the original regret guarantee of GNN-PE. Its quality depends on the WL kernel, the number of representatives $M$, and the similarity between molecules assigned to the same representative. The million-scale evaluation uses precomputed docking scores as surrogate rewards, which do not directly establish experimental binding affinity or biological activity and may inherit biases from the docking protocol and molecular library. \alg should therefore be used as a prioritization tool rather than as evidence of efficacy or safety and should be further considered testing on extensive datasets \cite{xu2026plate, hall2025database}. Finally, although the method reduces screening cost, accelerated virtual screening could also facilitate discovery of harmful compounds. Therefore, responsible use requires appropriate access controls, downstream experimental validation, and domain-expert oversight.
This work does not involve human participants or personally identifiable information. 
All experiments are conducted on publicly available molecular benchmark datasets and precomputed virtual-screening libraries, including QM9, ZINC, and the DrugImprover libraries for 3CLPro, 6T2W and RTCB, and are used in accordance with their original licenses and intended research purposes.

\section{Generative AI Usage}
Generative AI tools were used in a limited capacity. Claude was utilized for minor code construction, while ChatGPT was used for grammar and writing refinement.

\begin{acks}
Z.S. and C.L. were partially supported by IBM-UAlbany CEAIS Seed Grant (1201104-1-102522) and SUNY AI Platform Research Award (2026). V.K. was supported by NIH award 5R35GM153437. Y.L. was supported by NSF Award \#2125142. We thank anonymous reviewers and the area chair for their valuable input that led to improvements to the paper.
\end{acks}

\bibliographystyle{ACM-Reference-Format}
\bibliography{references}

\appendix

\section{Details of Experimental Setup}\label{app:exp_set}

\subsection{Settings of Baselines}
\label{appendix:baselines}
\noindent\textbf{GP Baselines.}
GP-UCB, GP-EI, and GP-TS use the same Gaussian-process framework and differ only in their acquisition functions. A fixed, randomly initialized two-layer GNN maps each molecule to a 128-dimensional embedding, which is standardized and cached. A radial basis function (RBF) kernel GP is then run for $T=300$ rounds, with the first five molecules selected uniformly at random. At each subsequent round, the GP posterior is updated using an incremental Cholesky update and the molecule maximizing the corresponding acquisition function is selected. We use an RBF length scale of $1.0$, output scale of $1.0$, observation-noise variance of $10^{-4}$, and jitter of $10^{-8}$. GP-UCB uses
\[
a_t(x)=\mu_t(x)+\beta_t\sigma_t(x),
\qquad
\beta_t=2\sqrt{\log(t+1)}.
\]
GP-EI uses expected improvement with exploration margin $\xi=0$, while GP-TS independently samples each candidate score from
$\mathcal{N}(\mu_t(x),\sigma_t^2(x))$. Random uniformly selects one molecule per round.

\noindent\textbf{\alg.}
\alg uses a two-layer GNN with hidden width $1024$ and learning rate $10^{-3}$. The model is warm-started and fine-tuned for at most 20 steps per training call, using one observation per optimizer step and reusing optimizer state across calls. It forms confidence bounds using a diagonal NTK approximation with exploration coefficient $\beta^2\approx1.34\times10^{-3}$ and regularization $\lambda\approx1.156\times10^{-3}$. In the million-molecule runs, the first 41 queries are uniformly random. Subsequent exploration follows Algorithm~\ref{alg:egnnpe}. After round $80$, candidates whose upper confidence bound falls below the best lower confidence bound are eliminated. To avoid full-domain scans, \alg uses $1000$ pivoted-Cholesky representatives for both exploration and elimination ($300$ for QM9 and ZINC settings). We evaluate full fine-tuning, last-layer tuning, and LoRA with rank $8$ and scaling factor $16$. We use the squared-error loss in eq.~\eqref{eq:loss} for warm-start fitting and initialize the diagonal precision vector to $\lambda\mathbf{1}_s$.

\noindent\textbf{GNN-SS.} GNN-SS uses the same GNN width, depth, learning rate, exploration coefficient, and regularization as \alg. It approximates NTK features using a Fast Johnson--Lindenstrauss projection to $2048$ dimensions and updates the projected covariance using each queried molecule. In the million-molecule runs, after the random warm-up, it samples 1,000 candidates uniformly without replacement at each acquisition round and selects the molecule maximizing
\[
a_t(x)=\mu_t(x)+\beta\sigma_t(x).
\]
GNN-SS trains with batch size $32$, selects one molecule per round, and uses no Laplacian positional encodings or representative clustering.

\noindent\textbf{GNN-UCB.} GNN-UCB uses a two-layer GNN with hidden width $1024$ and
  learning rate $10^{-3}$, matching \alg. The model is warm-started and fine-tuned for at most $20$ steps per training call, using one observation per optimizer step, with optimizer state reused across calls.
  Using a diagonal NTK uncertainty estimate with $\beta^2\approx1.341\times10^{-3}$ and
  $\lambda\approx1.156\times10^{-3}$ --- identical to \alg, so that the comparison isolates
  the algorithmic differences rather than hyperparameter tuning --- it selects

  \[
  a_t(x)=\mu_t(x)+\beta\,\sigma_t(x).
  \]

  Unlike \alg, it performs no elimination or domain compression and scans the full
  candidate pool at every round.

\section{Additional Experimental Results}
\label{sec:additional_experiments}

We evaluate \alg in both controlled graph-bandit benchmarks and million-scale drug-screening settings. For the controlled evaluation, we use the QM9 and ZINC datasets because they represent complementary molecular domains and are widely used benchmarks for evaluating bandit-based molecular optimization across distinct chemical distributions and objectives. The objectives are to maximize the HOMO--LUMO gap in QM9 and penalized LogP in ZINC. Following the original GNN-PE evaluation protocol, each run uses a candidate set of $|G|=1{,}000$ molecular graphs and an optimization horizon of $T=300$. We evaluate sequential decision quality using cumulative regret over the full optimization horizon and report the mean and variation across 10 random seeds. Within each seed, all methods are evaluated using the same candidate pool to ensure a fair comparison.

\subsection[Sanity Check: Decision quality on QM9 and ZINC]{Sanity Check: Decision quality on QM9 and ZINC}
\begin{figure*}[t]
    \centering
    \begin{subfigure}[t]{0.48\textwidth}
        \centering
        \includegraphics[width=\linewidth]{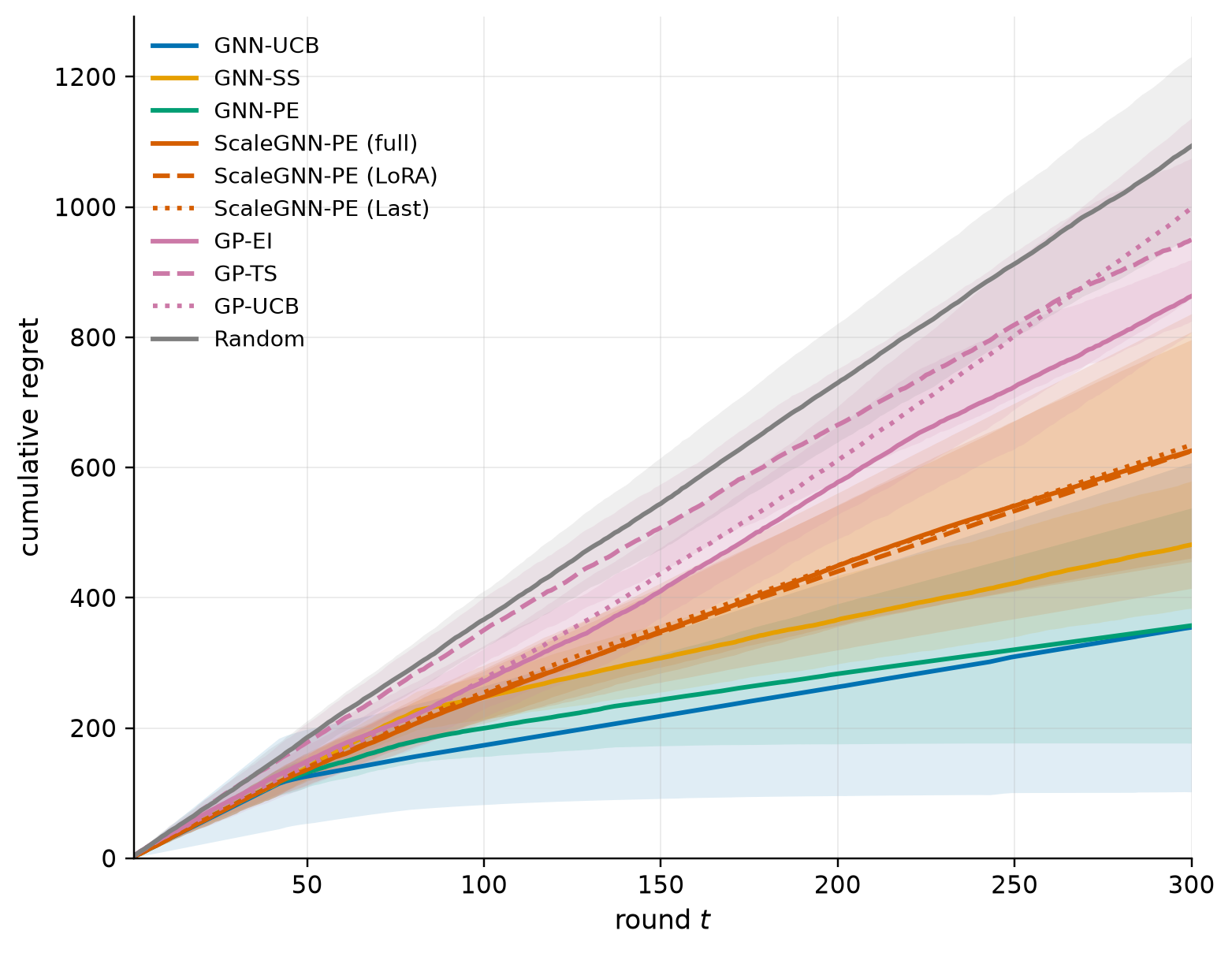}
        \caption{QM9: HOMO--LUMO gap optimization.}
        \label{fig:regret_qm9}
    \end{subfigure}
    \hfill
    \begin{subfigure}[t]{0.48\textwidth}
        \centering
        \includegraphics[width=\linewidth]{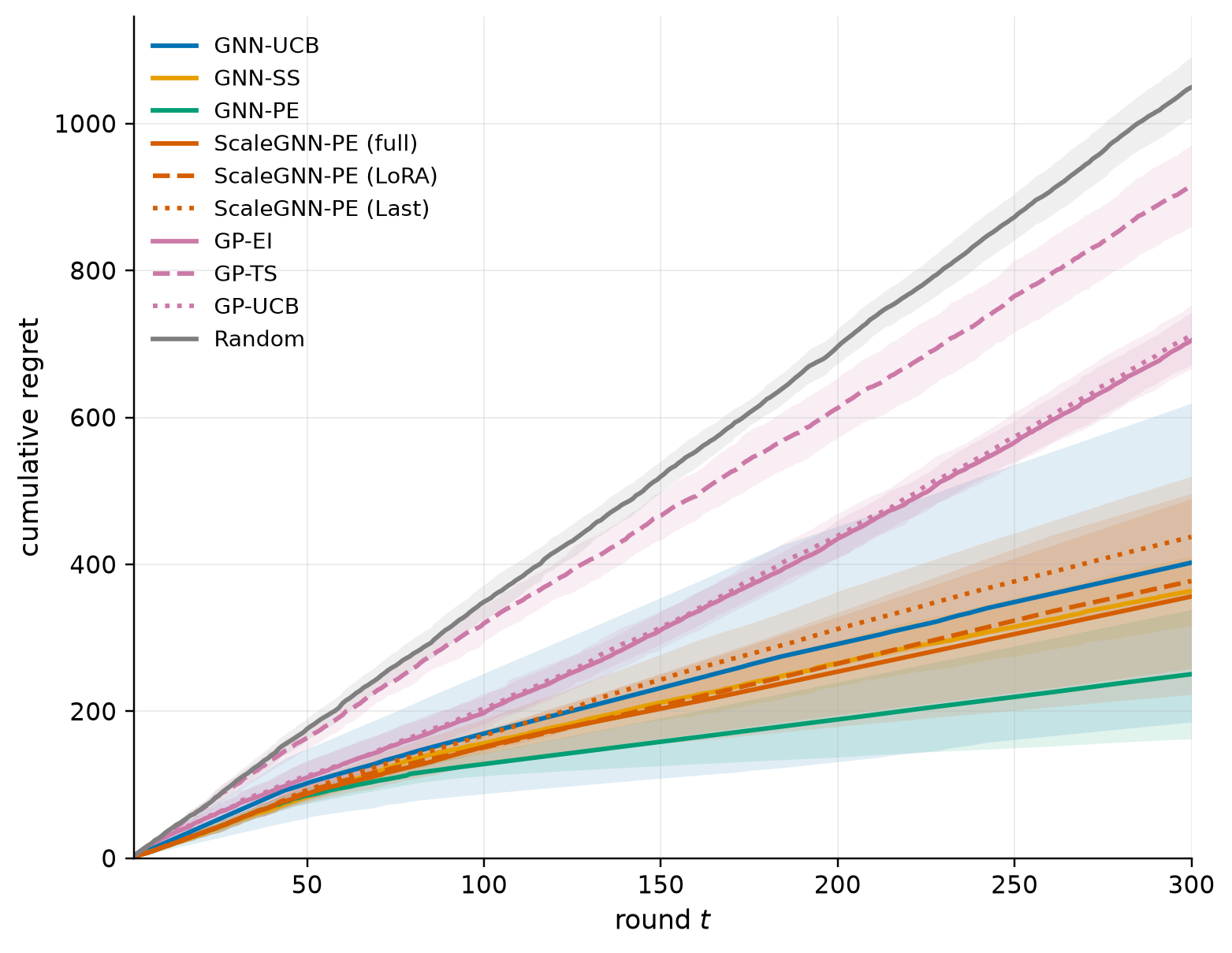}
        \caption{ZINC: penalized LogP optimization.}
        \label{fig:regret_zinc}
    \end{subfigure}
    \caption{Cumulative regret over $T=300$ rounds on QM9 and ZINC.
    In this figure, GNN-PE denotes the warm-start, full-scan variant. ScaleGNN-PE (full) fine-tunes all network parameters and uses representatives for both exploration and elimination. Curves show the mean over 10 random seeds, and shaded regions indicate one standard deviation on either side of the mean. Lower cumulative regret is better.}
    \Description{Two line plots compare cumulative regret over 300 rounds on QM9 and ZINC. On both datasets, the full representative-based method ends with higher cumulative regret than GNN-PE.}
    \label{fig:regret_qm9_zinc}
\end{figure*}

Figure~\ref{fig:regret_qm9_zinc} compares cumulative regret over $T=300$ rounds on QM9 and ZINC. Lower cumulative regret indicates that a method selects high-reward molecules more consistently throughout the optimization process. Across both datasets, all \alg variants substantially outperform random selection and the GP-based baselines, demonstrating that the phased graph-bandit structure remains effective after introducing parameter reuse and approximate candidate selection.

On QM9, GNN-PE and GNN-UCB achieve the lowest final cumulative regret of about $360$, while \alg reaches about $625$. Although the approximation reduces performance compared with full-scan graph-bandit methods, \alg still improves final regret by about $28\%$ over GP-EI, the best GP baseline on QM9, and $43\%$ over random selection. Full fine-tuning, LoRA, and last-layer tuning perform similarly, suggesting that the update strategy has little effect on QM9.

On ZINC, \alg performs closer to the graph-bandit baselines. Full fine-tuning reaches a final regret of about $356$, compared with about $250$ for GNN-PE and $360$ for GNN-SS, and $400$ for GNN-UCB. It therefore outperforms GNN-UCB and remains close to GNN-SS. LoRA performs only slightly worse, while last-layer tuning is weaker but still clearly better than the GP and random baselines.

Overall, \alg maintains competitive decision quality while avoiding the expensive full-pool operations of GNN-PE. However, these results are empirical and do not preserve the original theoretical regret guarantee.

\subsection{Ablation Studies}
\label{sec:ablation_studies}

\begin{table}[t]
\centering
\caption{Ablation of parameter reuse and pivoted-Cholesky approximation on QM9 and ZINC with $|G|=1{,}000$, $T=300$, and 10 random seeds. Exploration and Elimination denote representative-based (pivoted-Cholesky) approximation applied to the corresponding step. Lower values are better for cumulative regret, runtime, and peak CUDA memory.}
\label{tab:ablation_qm9_zinc}
\resizebox{\columnwidth}{!}{%
\begin{tabular}{llrrr}
\toprule
\textbf{Dataset} &
\textbf{Variant} &
\textbf{Cumulative Regret} &
\textbf{Time (min)} &
\textbf{CUDA (GB)} \\
\midrule
QM9
& Scratch + Full Scan
& $424.4 \pm 192.0$
& 3.10
& 4.01 \\
& Finetune + Full Scan
& $\mathbf{357.2 \pm 180.6}$
& 2.78
& 4.01 \\
& Finetune + Exploration Approx
& $480.9 \pm 165.4$
& 2.75
& 4.01 \\
& Finetune + Elimination Approx
& $488.3 \pm 173.3$
& 0.86
& 4.01 \\
& Finetune + Both Approx
& $625.7 \pm 170.5$
& \textbf{0.82}
& \textbf{1.77} \\
\midrule
ZINC
& Scratch + Full Scan
& $294.5 \pm 73.8$
& 3.40
& 4.08 \\
& Finetune + Full Scan
& $250.5 \pm 88.0$
& 3.01
& 4.08 \\
& Finetune + Exploration Approx
& $\mathbf{238.8 \pm 97.5}$
& 3.00
& 4.08 \\
& Finetune + Elimination Approx
& $279.0 \pm 92.0$
& 0.92
& 4.08 \\
& Finetune + Both Approx
& $356.3 \pm 133.3$
& \textbf{0.89}
& \textbf{1.51} \\
\bottomrule
\end{tabular}%
}
\end{table}

We ablate the two main components of \alg: parameter reuse across episodes and pivoted-Cholesky approximation of the exploration and elimination steps. The \emph{scratch--full} variant corresponds to the original GNN-PE training strategy, which reinitializes and retrains the GNN in every episode while scanning the complete candidate set. The \emph{finetune--full} variant warm-starts each episode from the parameters learned in the previous episode but retains exact candidate scanning. We then apply pivoted-Cholesky approximation only to the uncertainty-based exploration step, only to the confidence-based elimination step, or to both.

As shown in Table~\ref{tab:ablation_qm9_zinc}, warm-start fine-tuning consistently improves both decision quality and runtime. Relative to scratch training, it reduces cumulative regret from $424.4$ to $357.2$ on QM9 and from $294.5$ to $250.5$ on ZINC, while providing approximately $1.1\times$ faster execution on both datasets. Approximating the exploration step alone provides little runtime improvement because the full elimination scan remains, whereas approximating the elimination step reduces runtime by more than $3\times$ while preserving the full exploration procedure. Applying pivoted Cholesky to both steps gives the largest efficiency gain: compared with full warm-start fine-tuning, it is approximately $3.4\times$ faster and uses $2.3\times$ less GPU memory on QM9, and is approximately $3.4\times$ faster and uses $2.7\times$ less GPU memory on ZINC. This acceleration introduces a regret trade-off, particularly on QM9, indicating that approximating both exploration and elimination can reduce decision fidelity. Overall, the ablation shows that parameter reuse improves optimization quality without additional memory cost, while graph-domain approximation controls the trade-off but benefits a lot in terms of time and memory.
\subsection{Exploration Coefficient Tuning}

\begin{table}[t]
  \centering
  \caption{Exploration coefficient tuning for ScaleGNN-PE with both
  approximations enabled, on QM9 and ZINC with $|\mathcal{G}|=1{,}000$,
  $T=300$, and $10$ random seeds. Each row scales GNN-PE's coefficient $\beta^{2}$~\cite{kassraie2022graph} by the factor in the first column; the confidence-bound multiplier in eq.~\eqref{eq:eliminate} is $\beta=\sqrt{\beta^2}$. Lower cumulative regret is
  better. Values are mean $\pm$ standard deviation across seeds.}
  \label{tab:exploration-coef}
  \small
  \setlength{\tabcolsep}{5pt}
  \begin{tabular}{@{}crrrr@{}}
    \toprule
    Coef.\ $\times$ & $\beta^{2}$ & $\beta$ & Regret & $\pm$\,sd \\
    \midrule
    \multicolumn{5}{@{}l@{}}{\textit{QM9: HOMO--LUMO gap maximization}}\\
    $0.5$           & $6.707\times10^{-4}$ & $0.0259$ & $594.7$ & $191.0$ \\
    $1$ (default)   & $1.341\times10^{-3}$ & $0.0366$ & $625.7$ & $170.5$ \\
    $2$             & $2.683\times10^{-3}$ & $0.0518$ & $662.5$ & $162.2$ \\
    $4$             & $5.365\times10^{-3}$ & $0.0732$ & $707.5$ & $149.7$ \\
    \midrule
    \multicolumn{5}{@{}l@{}}{\textit{ZINC: penalized LogP maximization}}\\
    $0.5$           & $6.707\times10^{-4}$ & $0.0259$ & $347.0$ & $113.3$ \\
    $1$ (default)   & $1.341\times10^{-3}$ & $0.0366$ & $356.3$ & $133.3$ \\
    $2$             & $2.683\times10^{-3}$ & $0.0518$ & $380.6$ & $124.8$ \\
    $4$             & $5.365\times10^{-3}$ & $0.0732$ & $374.0$ & $129.2$ \\
    \bottomrule
  \end{tabular}
\end{table}
In \alg, $\beta$ scales the confidence bounds used for elimination in eq.~\eqref{eq:eliminate}. We inherit the coefficient $\beta^{2}=1.341321712\times10^{-3}$ (i.e.\ $\beta=0.0366$) from the original GNN-PE work of Kassraie et al.~\cite{kassraie2022graph} and sweep it over the multiplicative factors $\{0.5,\,1,\,2,\,4\}$, holding the regularizer
$\lambda\approx1.156\times10^{-3}$ and all remaining hyperparameters
fixed. For each setting we report cumulative regret over $T=300$ rounds
on the $|\mathcal{G}|=1{,}000$ QM9 and ZINC pools, using the variant with
pivoted-Cholesky approximation applied to both exploration and
elimination. Table~\ref{tab:exploration-coef} shows that doubling or quadrupling $\beta^2$ increases mean regret on both datasets relative to the default. A larger $\beta$ can retain more candidates during elimination, while molecules in the same cluster still share an exploration score (Equation~\eqref{eq:propagate}). Halving $\beta^2$ reduces mean regret by 31.0 on QM9 and 9.3 on ZINC, both smaller than the corresponding across-seed standard deviations. We retain the original GNN-PE setting for comparison across methods.
\end{document}